\pdfoutput=1
\documentclass[pdflatex,sn-basic,Numbered]{sn-jnl}

\usepackage{graphicx}
\usepackage{amsmath,amssymb}
\usepackage{booktabs}
\usepackage{array}

\graphicspath{{figures/}}

\newlength{\tblw}

\renewenvironment{table}[1][htbp]%
  {\begin{tableorg}[#1]\centering\tablebodyfont}%
  {\end{tableorg}}

\newenvironment{widetables}{%
  \renewenvironment{table}[1][]%
    {\begin{sidewaystableorg}\centering\tablebodyfont}%
    {\end{sidewaystableorg}}}{}

\newcommand{\papertitle}{Cost-Aware Benchmarking of Local, Global, and
  Foundation Models for Time Series Forecasting}
\newcommand{\shorttitle}{Cost-Aware Benchmarking of Forecasting Models}

\begin{document}

\title[\shorttitle]{\papertitle}

\author*[1]{\fnm{Iman} \sur{Kohyarnejadfard}}\email{iman.kohyarnejad@junction.ai}
\author[1]{\fnm{Vance} \sur{Reavie}}\email{vance.reavie@junction.ai}
\affil[1]{\orgname{Junction AI Inc}, \orgaddress{\city{Dallas}, \state{TX}, \country{USA}}}
\newcommand{\authororcids}{Iman Kohyarnejadfard,
  \url{https://orcid.org/0000-0002-7259-259X};
  Vance Reavie, \url{https://orcid.org/0009-0003-3346-1268}}

\abstract{
Selecting the optimal forecasting model is increasingly complex given the proliferation of local, global, and foundation families. Although different models yield varying levels of accuracy, practitioners must balance this performance against computational cost to select the optimal model for their specific data; yet, few published comparisons evaluate both metrics on datasets entirely unseen during training. We address this gap by benchmarking seventeen such models on a licensed panel of thousands of weekly retail series absent from every pretraining corpus. The evaluation employed a rolling-origin protocol with equal external tuning budgets, paired significance tests, a contamination audit, and compute measured on a single dedicated node. At the four-week horizon, four models were statistically indistinguishable in accuracy: Chronos-2, TimesFM-2.5, AutoARIMA, and N-HiTS. Their costs, however, spanned three orders of magnitude, from 2.3 to 3,404 compute-seconds per 1,000 series. 
The cheapest of the four, Chronos-2, was also the cheapest of all 17 models, and the most expensive, AutoARIMA, the most expensive of all 17. When accuracy cannot separate the leaders, cost decides. We also scaled the panel from 500 to 4,000 series, scoring every size on the same 500: N-HiTS, the strongest trained global model, gained only about 1\% in median per-series accuracy, while its cost per series fell from 103 times below AutoARIMA's to 677. On long, dense panels, model choice is therefore a cost decision, and the error measure must be fixed before the model. The evaluation harness, configurations, and results are publicly released.}


\maketitle

\section{Introduction}
\label{sec:introduction}

An organisation that forecasts at scale does not forecast a series; it
forecasts a panel. Thousands of products, sensors, servers, stores or
accounts, each with its own history, are re-forecast on the same
schedule for as long as they exist, and nobody looks at them one at a
time. The question is not just which model is the best; it is also
whether each model is worth what it costs. The problem was already stated in these terms when automatic model
selection was introduced, for ``over one thousand product lines that
need forecasting at least monthly'' by algorithms that must run
``without user intervention''~\citep{autoarima-hyndman-khandakar}, and
it has only grown since: production catalogues now run to ``millions of
items'' and ``hundreds of billions of training
points''~\citep{bose-demand-at-scale}, and monitoring platforms
generate series in numbers ``rendering fine-tuning or supervised
training of complex models per time series
infeasible''~\citep{toto-observability}. At that scale the choice of method
is an infrastructure decision as much as a statistical one. The
organisers of M5, the most recent of the Makridakis forecasting
competitions that have compared methods on thousands of real series
since 1982, said as much after a machine-learning method won, asking
that its gains be weighed against ``the extra expenses incurred by
skillful data scientists and powerful
infrastructure''~\citep{m5-accuracy-2022}, and a taxonomy of forecasting
methods notes that ``it is natural to consider a notion of computational
cost in addition to predictive accuracy when comparing forecasting
methods''~\citep{januschowski-criteria}. This paper takes that suggestion
literally, on a production-size panel, and reports what it changes.

The choice used to be simpler. For most of the history of the field a
forecaster picked a \emph{local} method, one that estimates every
parameter from the series it forecasts: the automatic autoregressive
integrated moving average (ARIMA) and exponential-smoothing selectors and
the Theta method, which the M3, M4 and M5 evidence still finds hard to
beat~\citep{makridakis-ml-vs-stat-2018,m4-competition-2020,m5-accuracy-2022}.
Then M5 was won by \emph{global} methods, which estimate one set of
parameters across the whole panel and borrow strength from the
cross-section: LightGBM models, used by every one of the top fifty
entries~\citep{m5-accuracy-2022}, and the deep networks that share one
set of weights across all series~\citep{nbeats,nhits,tft,patchtst}. And
in the last few years a third kind has arrived. A \emph{foundation}
method estimates its parameters on a corpus assembled elsewhere and
forecasts the panel without fitting anything, promising ``no additional
training burden and significantly reduced compute
requirements''~\citep{timesfm} to exactly those users. Each kind arrived
with a claim to be the right default. The theory of when the second
should beat the first exists, and its authors call the apparent
superiority of global models ``a question of
context''~\citep{local-vs-global-montero-manso}; the simulation evidence
calls understanding when they work ``arguably the most important open
problem currently in time series
forecasting''~\citep{hewamalage-global-simulation}. So the practitioner
running that job has three kinds of method, a literature that
describes each, and no answer to the question that matters: on a real
panel, where does one overtake another, and at what cost?

The published evidence does not settle it, for four reasons.

First, accuracy is reported without compute. M4 timed the methods it
could reproduce, found the times spanning orders of magnitude, and did
not rank on them, because ``efficiency, although of paramount importance
in real-life forecasting applications, was not used as a
criterion''~\citep{m4-competition-2020}; M5 reported no running times at
all~\citep{m5-accuracy-2022}. The foundation-model leaderboards report
none~\citep{gift-eval}, or report runtime on hardware that differs by
model family~\citep{fev-bench}, and architecture papers report the
training time of the proposed model alone~\citep{tft,patchtst}. A
practitioner reading those tables cannot weigh a percent of accuracy
against an hour of compute, which is the trade-off the deployment
decision turns on~\citep{green-ai-schwartz}.

Second, the evaluation data overlap the pretraining corpora. Tracing 22
foundation models across 401 public datasets, Meyer et al. find in a
recent preprint that ``[o]nly 6\% of these 401 datasets have never
appeared in any model's pre-training or fine-tuning
corpus''~\citep{leakage-meyer}; M5, the standard public retail benchmark,
is documented pretraining data for five of the six foundation models one
preprint audit examined~\citep{tsfmaudit}; and the leading leaderboard
concedes that the ``pre-training datasets of TimesFM, Chronos, and
Moirai exhibit partial data leakage issues'' with its own test
sets~\citep{gift-eval}. On public data, a zero-shot result may therefore be partly in-sample.

Third, benchmark panels are archival and hold their size fixed. The
series closest to a production panel that public benchmarks hold are
archives: the Dominick's scanner collection~\citep{monash-archive}, the
Walmart daily unit sales of M5~\citep{m5-accuracy-2022}, and, in the newest
benchmark built for foundation models, one monthly vehicle-sales series
and one daily aggregate of a 2009--2011 transaction
file~\citep{its-time}. To our knowledge no benchmark runs a present-day
production panel at a weekly cadence, and none varies the number of series,
although that count is the axis along which local and global costs
diverge and, in theory and in simulation, the axis along which global
models are expected to
gain~\citep{local-vs-global-montero-manso,hewamalage-global-simulation}.

Fourth, the error measure is treated as a convention when it is a choice
of winner. The competition-standard measures are ``degenerate in
commonly occurring situations''~\citep{mase-hyndman-koehler};
absolute-error measures reward a forecast of zero on intermittent series
while squared-error measures reward the
mean~\citep{kolassa-count-data-2016}; and in M4 one method moved 25
places between the symmetric mean absolute percentage error (sMAPE) and
the mean absolute scaled error (MASE)~\citep{m4-competition-2020}. Panels
with many zero observations are where these failures concentrate, and
many benchmarks report a single measure and rank on it.

We built the benchmark that practitioner would need, closing each gap on
one panel, and this paper reports what changes when they are closed. It
makes four contributions.

\begin{enumerate}
  \item \textbf{A cost-aware benchmark on clean, present-day production
    data.} Seventeen models, two naive baselines and five each from the
    local, global and foundation families, are run on a licensed weekly
    retail scanner panel of 7{,}473 series that appears in no pretraining
    corpus. A stratified 1{,}000 of them are scored over five rolling
    origins at four- and thirteen-week horizons, with an equal 20-trial
    external tuning budget for every model with a search space, three
    repeats, and every measurement taken on one pinned GPU node. Accuracy
    and compute-seconds per 1{,}000 series are reported together, and a
    contamination audit (Section~\ref{sec:contamination}) establishes by
    provenance and by date that no model could have seen the evaluation
    window. Four models from three families, Chronos-2, TimesFM, AutoARIMA
    and N-HiTS, are statistically indistinguishable at four weeks while
    their compute spans three orders of magnitude, and the cheapest model
    in the roster is a pretrained Transformer and the most expensive a
    classical method (Sections~\ref{sec:accuracy}--\ref{sec:joint}).
  \item \textbf{A demonstration that the measure decides the ranking, and
    a rule for choosing it.} On the panel's intermittent series, 14 of 17
    models change rank between sMAPE and MASE
    (Section~\ref{sec:accuracy}). Section~\ref{sec:metrics} chooses each
    measure for a specific failure of the alternatives rather than by
    convention, and sets out a testing protocol in which the series is
    the unit of analysis and the pairwise test is clustered by product
    subcategory, so that a national shock to one product, moving every
    market together, cannot inflate the evidence.
  \item \textbf{A scaling study on the same panel.} Four
    representative models are run over nested samples of 500 to 4{,}000
    series and scored on the same 500 series at every size, so that
    whatever the extra series bought is attributable to them and not to
    a change of sample (Section~\ref{sec:scaling}). Eight times more
    series improved N-HiTS by about 1\% at four weeks and not at all at
    thirteen, produced no crossover over the local leader, and cut its
    per-series compute by a factor of 6.6, so its cost advantage over
    AutoARIMA grew from 103 times at 500 series to 677 at 4{,}000.
 \item \textbf{A selection rule with its range stated.} On long, dense
    panels the choice within the leading group is a cost decision, not an
    accuracy contest, and on intermittent series the measure is chosen
    before the model (Section~\ref{sec:framework}). The rule holds across
    the whole range tested, from 500 to 4{,}000 series: at no size does
    the leading global model pull ahead of the local leader in accuracy,
    while its cost advantage keeps growing. Its limits are stated in terms
    of what was held fixed, the length of history and the character of
    the data (Section~\ref{sec:crossover}).
\end{enumerate}

The harness, configurations, seeds and full metric and timing tables are
released; the panel itself is licensed and is described so that a holder
of the same subscription can reconstruct it (Section~\ref{sec:datasets}).

Section~\ref{sec:background} fixes the three estimation regimes and the
panel properties the results are conditioned on; Section~\ref{sec:related}
reviews the methods, the benchmarks and the evaluation literature and
positions this study against them; Section~\ref{sec:metrics} settles the
measures and tests before any model is run. Section~\ref{sec:arena}
describes the data, the model roster, the contamination audit and the
protocol, and Section~\ref{sec:contest} reports accuracy, significance,
cost, scaling and the crossovers. Section~\ref{sec:framework} states the
selection rule and the range over which it holds, and
Sections~\ref{sec:discussion} and~\ref{sec:conclusion} discuss and
conclude.

\section{Background and Problem Formulation}
\label{sec:background}

The comparison in this paper rests on three kinds of method, local,
global and foundation, and the literature uses the words for them
loosely. ``Local'' is the least ambiguous, a model whose parameters are
estimated from the one series it forecasts. ``Global'' is applied to any
model trained on more than one series, ``foundation model'' to any large
pretrained network, and ``zero-shot'' to evaluations that, in some cases,
select a context length on the target data. This section defines each
kind by a single criterion, where a model's parameters come from, and
then sets out the few properties of a panel that the results depend on.

\subsection{Notation}
\label{sec:notation}

A panel is a collection of $N$ univariate series
$\mathcal{P} = \{y^{(i)}\}_{i=1}^{N}$, where $y^{(i)} = (y^{(i)}_1, \dots,
y^{(i)}_{T_i})$ is observed at a fixed cadence over $T_i$ periods. A forecast origin $t_0$, with $t_0 + h \le T_i$, splits each series into
the history
$y^{(i)}_{1:t_0}$ a method may use and the future it is scored on. For a
horizon $h$, a forecasting method $f$ maps the history --- and, for some
methods, the histories of the other series in the panel or of series outside
it --- to point forecasts $\hat{y}^{(i)}_{t_0+1:t_0+h}$, and, where the
method supports it, to predictive quantiles. Evaluation is rolling-origin: a
set of $K$ origins $t_1 < \dots < t_K$ is fixed in advance, each origin is
forecast at every horizon, and the loss at each origin is computed against
the realised values with the metrics of Section~\ref{sec:metrics}. The
protocol instantiates this with $K = 5$, $h \in \{4, 13\}$ and an expanding
history (Section~\ref{sec:protocol}).

Two numbers are attached to every method. The first is its error, summarised
per horizon as the median of a scale-free loss over series and origins. The second is
its compute, the wall-clock seconds of one fit plus one predict over the
panel, normalised to 1{,}000 series (Section~\ref{sec:cost-instrumentation}).
The results are read on both axes at once, and the rest of this section says
why they must be.

\subsection{Local, global and foundation models}
\label{sec:paradigms}

Three regimes of parameter estimation cover the roster, and the boundary
between them is estimation, not architecture. Following
Januschowski et al., a \emph{local} method estimates its parameters
``independently for each time series'', and a \emph{global} method estimates
them ``jointly from all available time series''~\citep{januschowski-criteria}.
Two consequences of that definition are easy to overlook. First, the
distinction
``is about how the parameters of the model are estimated, and does not imply
a particular (in-)dependence structure between the time
series''~\citep{januschowski-criteria}: a global model can, and in this
roster every one does, forecast each series from its own history alone.
Globality and multivariate modelling are orthogonal
concepts~\citep{local-vs-global-montero-manso}, and the models here are
global and univariate. Second, the same model class can be run in either
regime~\citep{januschowski-criteria}, which is why LightGBM appears twice in
the roster: fit per series it is local, fit once across the panel it is
global, and nothing else changes. PatchTST's ``channel-independence'', under
which every series ``shares the same embedding and Transformer
weights''~\citep{patchtst}, is cross-sectional parameter sharing under
another name, and N-HiTS, DLinear and TFT share parameters in the same
sense~\citep{nhits,dlinear,tft}. The automatic statistical selectors
(AutoARIMA, AutoETS, AutoTheta) are local in the strictest form: each
series receives not only its own parameters but its own model search.

The empirical case for global estimation came first; the theory followed
and explained it.
Montero-Manso and Hyndman show that every forecast a local algorithm can
produce, a global algorithm can also produce, so ``global methods are not
more restrictive than local methods''~\citep{local-vs-global-montero-manso};
the cost is that the global model must carry a longer memory to match, and
the reward is that ``the complexity of local methods grows with the size of
the set while it remains constant for global
methods''~\citep{local-vs-global-montero-manso}. The same authors are
careful about the limits of the argument: on a series in isolation the local
approach has the better worst-case error, and ``the seemingly superior
performance of global models is a question of
context''~\citep{local-vs-global-montero-manso}. Simulation makes the context
concrete. Global models are competitive on homogeneous series and win when
the dynamics are non-linear; local models win on heterogeneous linear data of
sufficient length; and when the series count grows at fixed length, local
models do not improve while global ones do~\citep{hewamalage-global-simulation}.
That last asymmetry, what happens as the number of series grows, is the
question this paper puts to a real panel in Section~\ref{sec:scaling}, and
Hewamalage et al. call the question of when global models outperform
univariate benchmarks ``arguably the most important open problem currently
in time series forecasting''~\citep{hewamalage-global-simulation}.

The third regime estimates its parameters somewhere else entirely. A
foundation model is, in the generic definition, a model ``pre-trained on vast
amounts of data'' and applied to tasks it was not fit
for~\citep{liang-tsfm-survey}; a time series foundation model aims ``to
provide zero-shot forecasting across domains by pretraining (potentially)
large sequence models on broad collections of real-world time
series''~\citep{tabpfn-ts}. For the purposes of a benchmark that definition
is an aim, not a test, so we tighten it to an operational one: a
\emph{foundation} method is one whose parameters were estimated on a corpus
disjoint from the target panel and are applied to the panel with no
re-estimation of any kind. ``Zero-shot'' then means what Liang et al. call
direct usage, ``no further fine-tuning on the target
datasets''~\citep{liang-tsfm-survey}, and we hold to the strict form: no
fine-tuning, no checkpoint selection, and no choice of context length on
target data, which some leaderboard evaluations
permit~\citep{gift-eval}. Chronos's own taxonomy of ``local models that
estimate parameters for each time series individually; task-specific models
trained or fine-tuned for each task separately; and pretrained models which
do not perform task-specific training''~\citep{chronos-v1} is the same
three-way split, and our global family is its task-specific tier. One
member of the foundation family stretches the definition in a useful
direction. TabPFN-TS forecasts with a tabular model whose backbone ``is
pretrained solely on synthetic tabular data''~\citep{tabpfn-ts,
tabpfn-v2-nature}: its corpus is not only disjoint from the panel but
contains no real time series at all, which is what makes it the
contamination control of Section~\ref{sec:contamination}.

Seen this way the three regimes are three sources of statistical strength
--- the series' own history, the cross-section of the panel, and an
external corpus --- and each carries a cost structure that the accuracy
tables never show. Januschowski et al. decompose the cost of a periodic
forecast into experimentation, training and inference, and observe that
``in popular implementations of local models, (2) and (3) are conflated as
the parameters are re-estimated for each forecast, while for global models,
(2) and (3) are separate steps''~\citep{januschowski-criteria}. A local
method therefore pays its full price at every series and every origin; a
global method pays once per panel and amortises; a foundation method pays
a fixed checkpoint-load cost, trains nothing, and pays the rest at
inference, per series, while its pretraining cost is sunk before the
practitioner arrives. This paper measures that price alongside accuracy,
on the same runs. Its compute axis records what a user of each method
actually pays, one fit plus one predict, and leaves pretraining and
hyperparameter search outside the ledger; a Green AI accounting would
include the search, while treating a released pretrained model as a cost
already paid~\citep{green-ai-schwartz}. Its accuracy axis scores the same
forecasts with the measures of Section~\ref{sec:metrics}, and no result
in the paper is read on one axis without the other.

\subsection{The characteristic vector}
\label{sec:characteristics}

Which regime wins depends on the panel, so the panel has to be described in
terms that transfer. Wang, Smith and Hyndman proposed replacing a series by
``some global measures of the characteristics of the time
series''~\citep{wang-characteristic-clustering}; Kang, Hyndman and
Smith-Miles mapped such features to method performance and showed that
``conclusions based on the M3 competition data will not necessarily hold for
other collections of time series with different distributions in the
feature space''~\citep{kang-instance-spaces}; and the feature-based
selection methods that placed second in M4 and their successors use the
same vocabulary to choose or weight methods per
series~\citep{fforma,fforms-meta-learning}. That literature's feature sets
are rich (spectral entropy, strengths of trend and seasonality from a
seasonal-trend decomposition by Loess (STL)~\citep{stl-cleveland-1990,wang-characteristic-clustering},
autocorrelation structure) and
Kang et al. are explicit that ``the specific features we have chosen here
are only illustrative''~\citep{kang-instance-spaces}. We use a smaller
vector, chosen by one rule: a property enters it only if the experiments of
Sections~\ref{sec:accuracy}--\ref{sec:crossover} vary it or condition on it.

\begin{itemize}
  \item \textbf{Cardinality} $N$, the number of series in the panel. This
    is the axis along which the local and global cost structures diverge
    and along which global accuracy is expected to improve; it is the axis
    the ladder of Section~\ref{sec:scaling} varies, from 500 to 4{,}000.
  \item \textbf{Length} $T$, the observed periods per series, and the
    \textbf{seasonal ratio} $T/m$ for a seasonal period $m$: the number of
    seasonal cycles a local model has to estimate seasonality from.
    ``Long series'' throughout means a panel with several such cycles
    behind every forecast origin.
  \item \textbf{Intermittency}, the share of a series' observed periods
    with a zero value, with a series counted as intermittent at a zero
    share of 0.05 or more. Intermittency is a property of the aggregation
    level as much as of the product, since aggregation along any dimension
    makes intermittent series dense~\citep{kolassa-count-data-2016}, and it
    is the property that decides which error measures are admissible
    (Section~\ref{sec:metrics}).
  \item \textbf{Horizon} $h$, in periods, relative to the cadence; results
    are reported per horizon and never pooled, because the ordering of
    methods is allowed to differ between a short horizon and a long one.
  \item \textbf{Compute budget} $B$, a ceiling in compute-seconds per
    1{,}000 series. It is the only entry that describes the user rather
    than the data, and it is the one the selection rule of
    Section~\ref{sec:framework} turns on.
\end{itemize}

The panel's own values are reported in Section~\ref{sec:datasets}. Two
entries the meta-learning literature would include are left out
deliberately. Strength of seasonality is not varied here; what the
comparison needs from it, how many cycles a local model can learn it
from, is carried by $T/m$, and how much of it the panel has is visible in
the seasonal naive's standing in Section~\ref{sec:accuracy}. Cross-series
homogeneity, which the simulation evidence identifies as decisive for
global models~\citep{hewamalage-global-simulation}, has no agreed measure,
since ``none of the works attempts to define or analyse the characteristics
of such `relatedness'\,''~\citep{hewamalage-global-simulation}, so the
vector carries no entry for it; the panel's homogeneity is instead stated
directly in Section~\ref{sec:datasets}, as one domain, one cadence and one
aggregation level.

\subsection{Problem statement}
\label{sec:question}

Given a panel with characteristic vector $(N, T/m, \text{intermittency}, h)$
and a budget $B$, which estimation regime should a practitioner choose, and
under which error measure should the choice be judged? The arguments above
point to crossovers rather than to a winner: a cardinality at which global
estimation overtakes local, a history length below which a pretrained model
overtakes a trained one, and a change of data character under which the
rankings reorder. The measure is a separate matter, settled in
Section~\ref{sec:metrics} before any model is run, because on intermittent
series it changes the ordering by itself. Sections~\ref{sec:accuracy}
to~\ref{sec:joint} report accuracy and compute jointly on one production
panel; Section~\ref{sec:scaling} tests for the first crossover; and
Section~\ref{sec:crossover} says which of the three the evidence settles.
Section~\ref{sec:framework} turns what was found into a rule, stated
together with the range of the vector over which it was observed.

\section{Related Work}
\label{sec:related}
Three bodies of work bear on this paper: the methods themselves, grouped by the three estimation regimes of Section~\ref{sec:paradigms}; the benchmarks that compare them; and the evaluation literature on how such comparisons should be scored and tested. Each strand is reviewed with attention to the gap it leaves, and Section~\ref{sec:positioning} places this study against the benchmarks it most resembles.

\subsection{The three families}
\label{sec:related-families}

\paragraph{Local methods.} The local family is the one the M competitions
built. Hyndman and Khandakar turned ARIMA into something a practitioner
could run over thousands of series without looking at any of them: their
algorithm searches the space of orders for each series by information
criterion, and the same package does the same for exponential
smoothing~\citep{autoarima-hyndman-khandakar}. With Theta and the
damped-trend methods, these selectors made up the set that dominated
M3~\citep{makridakis-ml-vs-stat-2018}, and that record is why they sit in
the roster as baselines rather than as curiosities. When Makridakis and
colleagues later ran ten machine-learning methods against eight statistical
ones on the 1{,}045 monthly M3 series, the statistical group won on both
sMAPE and MASE at every horizon, and the seasonal random walk on its own
beat half of the machine-learning entries~\citep{makridakis-ml-vs-stat-2018}.
That study was also an early example of putting compute next to accuracy.
It reported run time relative to the naive method, from 1.7 for Theta to
73.5 for ARIMA and above 4{,}000 for one neural variant, and concluded that
``if ML methods are to be applied by business and non-profit organizations,
their computational requirements must be reduced
considerably''~\citep{makridakis-ml-vs-stat-2018}. Prophet joined the
family by adoption rather than by evidence: its published validation is a
single daily series against four R baselines, and its authors define scale
so as to leave out ``the typical considerations of scale: computation and
storage''~\citep{prophet-taylor-letham}. Gradient
boosting~\citep{lightgbm-ke} completes the family. Every one of the top
fifty M5 entries used it~\citep{m5-accuracy-2022}, and although it is
usually trained across series, it can be fit to one series at a time, which
is how it appears here.

\paragraph{Global methods.} The move to estimating one model across many
series is the story of M4 and M5. M4 was the warning. Every pure
machine-learning entry lost to the combination benchmark, and the
organisers put that down to ``the limited usage of cross-learning'' and to
the short series, while the three entries at the top were the first to
pool information across series~\citep{m4-competition-2020}. M5 was the
turn. On 42{,}840 daily retail series, every one of the top fifty entries
used LightGBM trained across the panel, and M5 ``was the first competition
where all of the top-performing methods were both `pure' ML approaches and
better than all statistical benchmarks''~\citep{m5-accuracy-2022}. The same
report keeps the result in proportion: 92.5\% of teams failed to beat an
exponential-smoothing benchmark, and the top fifty's average advantage
shrank to 3\% at the product-store level~\citep{m5-accuracy-2022}.

The deep models followed a line of their own. DeepAR trained one
autoregressive network with a count likelihood across an e-commerce
catalogue~\citep{deepar,bose-demand-at-scale}; N-BEATS was the first deep
model reported to beat the M4 winner, by an OWA of 0.795 against
0.821~\citep{nbeats}; N-HiTS followed it with hierarchical
interpolation~\citep{nhits}; and the Temporal Fusion Transformer separated
static, observed and known-future covariates and tuned the deep baselines
it ran against under an equal random-search budget~\citep{tft}. Then the
Transformer branch was interrupted by the linear critique: a one-layer
linear model matched or beat the long-horizon Transformers of its day on
the standard suites, and on one of those suites a naive forecast beat them
all~\citep{dlinear}. PatchTST answered with patch tokens and channel
independence, ``shar[ing] the same embedding and Transformer weights across
all the series'', and reported a 21\% reduction in MSE over the best
Transformer baselines~\citep{patchtst}. The branches that followed
(variate-token attention and mixing~\citep{itransformer,softs,card},
covariate-aware patching~\citep{timexer}, multiscale and dense
MLPs~\citep{timemixer,tsmixer,tide}, frequency models with fewer than 10k
parameters~\citep{fits,sparsetsf}, and state-space or recurrent
backbones~\citep{timemachine,s-mamba,bi-mamba-plus,xlstm-mixer}) still
compete on the same long-horizon suites, on normalised MSE and rarely with
a significance test, a culture whose fragility
Section~\ref{sec:related-benchmarks} returns to. Two findings from that
line matter here. The ranking of these architectures depends on the dataset
and the horizon, and after a full hyperparameter search the models come
out comparable~\citep{no-champions-brigato}; and the few papers that
evaluate on M4 with MASE find the older multilayer perceptron (MLP) models
still competitive~\citep{card,timemixer}.

\paragraph{Foundation methods.} Pretrained forecasters are the youngest of
the three families and already have a published taxonomy, by
architecture, pretraining objective and adaptation
route~\citep{liang-tsfm-survey}. What that survey does not document is
what each model was trained on, and for this study the corpora are the
part that matters, because Section~\ref{sec:contamination} has to ask
whether any of them could contain our panel. 

Chronos started the line by tokenising series for a language-model
backbone and training on 28 public datasets of about 84 billion
observations, augmented and mixed with roughly ten percent synthetic
series; its three retail datasets were held out as zero-shot
tests~\citep{chronos-v1}. Chronos-2 keeps the real data of the Chronos and
GIFT-Eval pretraining collections and learns its covariate and
multivariate abilities entirely from synthetic data~\citep{chronos-2}.
TimesFM is a decoder-only model of 200 million parameters trained on about
100 billion points, largely Wikipedia page views, with Google Trends,
synthetic series and Favorita daily sales as its one retail
source~\citep{timesfm}. Moirai introduced LOTSA, 27 billion observations
across nine domains, of which sales are under 1\% but include M5, Favorita
and Car Parts~\citep{moirai}; its mixture-of-experts successor appeared at
ICML 2025 and its decoder-only successor is a
preprint~\citep{moirai-moe,moirai-2}. Toto was pretrained on about 2.4
trillion points, 43\% of them proprietary observability metrics, a third
synthetic, and public data from the GIFT-Eval and Chronos collections,
Dominick's among them~\citep{toto-observability}; its successor is a
preprint~\citep{toto-2}. TTM is the small end of the family: one to five
million parameters pretrained on about a billion windows from Monash and
LibCity, with nothing coarser than daily~\citep{ttm-granite}. TiRex is an
xLSTM model whose corpus mixes Chronos data, synthetic series and
GIFT-Eval pretraining data including Favorita, and whose authors audited
and reported the overlap of Moirai, TimesFM and TTM with the GIFT-Eval
test data~\citep{tirex}. 

The line runs well beyond the roster. Time-MoE scales a mixture of
experts to a billion parameters on a Time-300B corpus that contains M5,
Favorita and Dominick's~\citep{time-moe}; Timer and its long-context
successor are generative decoder-only models~\citep{timer,timer-xl};
MOMENT is a masked encoder whose corpus contains the Dominick's weekly
panel and which Theta and exponential smoothing (ETS) beat zero-shot on M3
and M4~\citep{moment}; Sundial uses flow matching~\citep{sundial}, UniTS
is multi-task~\citep{units}, and the documented corpora of two further
models include M5~\citep{yinglong,kairos}. Two members sit at the edges of
the definition: VisionTS forecasts with an ImageNet-pretrained masked
autoencoder and no time series pretraining at all~\citep{visionts}, and
TabPFN-TS with a tabular model pretrained on synthetic tables
only~\citep{tabpfn-ts,tabpfn-v2-nature}. Lag-Llama, a preprint whose
zero-shot results trail supervised deep models, and TimeGPT, a commercial
model whose training data are described only as ``over 100 billion data
points'', are noted but not audited~\citep{lag-llama,timegpt-1}.

\subsection{Benchmarks and their limits}
\label{sec:related-benchmarks}

The M competitions set the form: many series, fixed horizons, a scale-free
error, and a ranking. M4 measured the time each method took to reproduce,
found it spanning orders of magnitude, and still did not rank on it,
recording that efficiency was not used as an evaluation criterion and
proposing monetary cost as a future measure~\citep{m4-competition-2020}.
M5 recorded that the value of machine
learning ``should be carefully assessed by investigating whether the value
added by these approaches in terms of accuracy is meaningful compared with
their costs'', and reported no running times~\citep{m5-accuracy-2022}. The
Monash archive was built because deep-forecasting papers were evaluating
on ``a mere two to seven datasets''; it runs thirteen baselines at library
defaults from a fixed origin, reports execution times only in a
supplementary appendix, and observes that global models win on
intermittent data while simple methods win on short, unrelated
series~\citep{monash-archive}. TFB documents ``stereotype bias against
traditional methods'' in the long-horizon literature, showing that linear
regression and vector autoregression, which those papers leave out of
their baselines, beat the recent Transformers on several datasets, and it
shows that discarding the last incomplete test batch, on its own, moves
reported errors with the batch size~\citep{tfb}.

The foundation-model benchmarks added the family and inherited the
omissions. GIFT-Eval spans 23 datasets and 144{,}000 series with a
pretraining split it certifies leakage-free, concedes partial leakage
between the public TimesFM, Chronos and Moirai checkpoints and its own test
sets, and demonstrates the effect by comparing Moirai pretrained with and
without the overlapping data. It reports no compute, and its statistical
baselines ran under a one-day cap with a fallback to the seasonal
naive~\citep{gift-eval}. fev-bench, a preprint, reports runtime for every
model, normalised per hundred series, with the caveat that its pretrained
models ran on a GPU and its statistical models on CPU instances, and it
replaces leakage-free evaluation with self-reported overlap because it
``prioritizes broad coverage, fast evaluation, and suitability for model
development over fully leakage-free evaluation''~\citep{fev-bench}. TIME
rebuilds the test set from data new to benchmarks on the argument that
``[l]egacy datasets \dots\ are likely to have been partially ingested into
large-scale pre-training corpora'', covers foundation models only, and
reports no compute~\citep{its-time}.

Three studies establish that benchmark conclusions are fragile in ways
that a single leaderboard cannot show. Roque et al. find that with four
datasets, the number most papers report, ``46\% of methods could be deemed
best in class, and 77\% could rank within the top three'', and that deep
models are the most sensitive to dataset selection~\citep{cherry-picking-roque}.
Brigato et al., across eight architectures and 14 datasets with about
5{,}000 tuned networks, find ``no single model consistently outperforms all
the baselines'', that a Friedman test cannot separate nine models on mean absolute error,
and that once efficiency is weighed most architectures fail to beat
DLinear~\citep{no-champions-brigato}. And Hewamalage et al. show that on
the exchange-rate suite the naive forecast beats Autoformer at every
horizon, although Autoformer ``takes hours to run on CPU or alternatively
needs a GPU with 24GB of memory''~\citep{eval-pitfalls-hewamalage}.
What none of these studies does is measure, on one machine and one
workload, the compute of classical, trained and pretrained methods alike,
and none of those that include retail data evaluates on series outside
the pretraining corpora of the models under test.

\subsection{Forecast evaluation}
\label{sec:related-evaluation}

The measures and tests used here are argued in Section~\ref{sec:metrics}; this
paragraph records their lineage. Hyndman and Koehler showed the
competition-standard measures to be degenerate in common situations and
proposed the scaled error~\citep{mase-hyndman-koehler}; Makridakis had
already observed that the ranking of methods depends on the accuracy
measure used~\citep{makridakis-smape-1993}; Kolassa carried the critique to count
data, where absolute-error measures reward a zero
forecast~\citep{kolassa-count-data-2016}; and Hewamalage, Ackermann and
Bergmeir catalogued the pitfalls that let non-competitive methods appear
competitive~\citep{eval-pitfalls-hewamalage}. Cerqueira, Torgo and Mozeti\v{c}
supply the empirical case for order-preserving evaluation over
cross-validation on non-stationary data~\citep{cerqueira-performance-estimation}.
Proper scoring rules and the calibration--sharpness paradigm come from
Gneiting and colleagues~\citep{gneiting-raftery-2007,gneiting-calibration-2007}.
The pairwise test descends from Diebold and
Mariano~\citep{diebold-mariano-1995}, whose small-sample behaviour Harvey,
Leybourne and Newbold corrected~\citep{harvey-leybourne-newbold-1997} and
whose intended use Diebold later restated as ``comparing forecasts, not
models''~\citep{diebold-twenty-years-later}. Rank-based comparison across
many problems follows Dem\v{s}ar~\citep{demsar-2006}, extended to all-pairwise
designs by Garc\'{\i}a and Herrera~\citep{garcia-herrera-2008} and qualified by
Benavoli, Corani and Mangili's demonstration that mean-rank post-hocs
depend on the pool~\citep{benavoli-2016}. The leakage literature is
younger. Meyer et al. trace 22 foundation models across 401 public datasets
and find only 6\% of the datasets absent from every model's pretraining or
fine-tuning corpus~\citep{leakage-meyer}; TSFMAudit documents M5 as
pretraining data for five of six audited models and shows that behavioural
probes detect contamination only weakly~\citep{tsfmaudit}. Finally, the
feature-based selection literature --- characteristic vectors for
series~\citep{wang-characteristic-clustering}, instance spaces that map
features to method performance~\citep{kang-instance-spaces}, the
meta-learner that placed second in M4 by weighting a pool of local
methods~\citep{fforma} and its model-selection
counterpart~\citep{fforms-meta-learning} --- is the prior art for any
rule that chooses a method from data properties. It chooses among local
methods on accuracy alone; a rule that includes global and pretrained
methods and a compute budget is the extension Section~\ref{sec:framework}
attempts.

\subsection{Positioning}
\label{sec:positioning}

Table~\ref{tab:positioning} sets this study beside the benchmarks it most
resembles on six properties: the families covered, and the cost, scale,
contamination, testing and guidance gaps the review above identifies. No
prior study fills
every column. The competitions cover no pretrained models and, at most,
measured time without ranking on it; the archives and long-horizon suites
report compute partially or not at all and test nothing; the
foundation-model benchmarks report either no compute or compute on
   hardware that differs by family, and rely on self-reported, split-level or freshness-based leakage control on public data.

\begin{table}[htbp]
\centering
\caption{Prior benchmarks against this study. Families: L local, G global,
  F foundation. Cost: whether compute is reported for every method under
  comparison. Scale: series or tasks scored. Contamination: how overlap
  between evaluation data and pretraining corpora is handled. Tests:
  significance testing across methods (MCB: multiple comparisons with the
  best). Guidance: whether a selection rule is derived.}
\label{tab:positioning}
\footnotesize
\setlength{\tabcolsep}{3pt}\setlength{\tblw}{\dimexpr\linewidth-36pt\relax}
\begin{tabular}{@{}>{\raggedright\arraybackslash}p{0.156\tblw}>{\raggedright\arraybackslash}p{0.088\tblw}>{\raggedright\arraybackslash}p{0.170\tblw}>{\raggedright\arraybackslash}p{0.143\tblw}>{\raggedright\arraybackslash}p{0.170\tblw}>{\raggedright\arraybackslash}p{0.143\tblw}>{\raggedright\arraybackslash}p{0.130\tblw}@{}}
\toprule
Benchmark & Families & Cost & Scale & Contamination & Tests & Guidance \\
\midrule
M4~\citep{m4-competition-2020} & L, hybrid & replication time, not ranked & 100{,}000 series & n/a (pre-2020) & MCB & combination lesson \\[2pt]
M5~\citep{m5-accuracy-2022} & L, G & none & 42{,}840 series & n/a & MCB, independence caveat & none \\[2pt]
Monash~\citep{monash-archive} & L, G & appendix only & 30 datasets & none & none & qualitative \\[2pt]
TFB~\citep{tfb} & L, G & inference time, deep models only & 8{,}068 series, 25 datasets & none & none & by characteristics \\[2pt]
GIFT-Eval~\citep{gift-eval} & L, G, F & none & 97 tasks, 144{,}000 series & clean pretraining split; leakage shown & none & none \\[2pt]
fev-bench~\citep{fev-bench} & L, G, F & runtime, hardware differs by family & 100 tasks & self-reported & bootstrap intervals & none \\[2pt]
TIME~\citep{its-time} & F & none & 98 tasks, 50 datasets & by freshness & none & none \\[2pt]
No champions~\citep{no-champions-brigato} & G & throughput, memory & 14 datasets & n/a & Friedman, sign & rules shown to fail \\[2pt]
Gao et al.~\citep{nca-precedent-gao-2025} & L & none & 3 series & none & none & none \\[2pt]
\textbf{This study} & L, G, F & compute-seconds per 1{,}000 series, one node, every method & 1{,}000 of 7{,}473 series; ladder to 4{,}000 & licensed private panel; provenance and dates audited; synthetic-only control & clustered pairwise, Friedman--Nemenyi, Wilcoxon--Holm & cost rule with stated range \\
\bottomrule
\end{tabular}
\end{table}

The closest study in form is that of Gao, Jafari and Jafari, who compare
the ARIMA family with recurrent, sequence-to-sequence and Transformer
networks on one target series from each of three public datasets, using
scale-dependent errors after min--max scaling and a single split, and
conclude that the simpler recurrent models suffice~\citep{nca-precedent-gao-2025}.
The present study extends that comparison to global and pretrained models,
to compute cost measured on one node for every method, to significance
testing and contamination control, and to a naive baseline, which at four
weeks six of the sixteen other methods compared here fail to beat.

\section{Error Measures and Statistical Testing}
\label{sec:metrics}

The error measures and the tests were fixed before any model was run,
because the choice of measure is not neutral. Squared errors reward the
mean of the predictive distribution and absolute errors its median;
percentage errors are undefined or distorted at zero; and on intermittent
series the measure can reorder the methods it compares
(Section~\ref{sec:ranking-flip}). A benchmark that picks its measure by
convention picks its winner by convention. This section states which
measures are used, what each rewards, and how the differences they report
are tested.

\subsection{Metric families and their pathologies}
\label{sec:metric-families}

Three kinds of measure are used in this paper. Two score a point
forecast: percentage errors, which divide by the actual value and so are
undefined wherever that value is zero, and scaled errors, which divide by
an in-sample constant of the series and are defined at every
observation. The third, proper scoring rules, scores a predictive
distribution rather than a single number. Scaled errors are the primary
point measures here; a percentage error is reported only so that the
results can be read against earlier work, and the proper scores are
taken up last.

\paragraph{Percentage errors.} The mean absolute percentage error (MAPE)
divides each error by the actual value and averages the result. Its appeal
is practical: the score is unit-free, so it can be compared across series
of any scale, and a figure such as a ten percent error needs no
explanation. Hyndman and Koehler accept that ``if all data are positive
and much greater than zero, the MAPE may still be preferred for reasons of
simplicity''~\citep{mase-hyndman-koehler}. The trouble starts where that
condition fails. The measure is ``infinite or undefined if $Y_t = 0$ for
any $t$ in the period of interest'' and has ``an extremely skewed
distribution when any $Y_t$ is close to
zero''~\citep{mase-hyndman-koehler}, and the forecast that minimises it is
biased towards low values~\citep{kolassa-count-data-2016}. The symmetric
variant, sMAPE, divides by the sum of the actual and the forecast instead,
which keeps the score finite unless both are zero and bounds it above on
non-negative data; it was proposed to keep the convenience of a percentage
while allowing ``meaningful relative
comparisons''~\citep{makridakis-smape-1993}. It does not remove the
problems. At a zero actual ``its contribution is two, regardless of the
point forecast''~\citep{kolassa-count-data-2016}, which is 200 on the
percentage scale of our tables, so at those points it cannot tell one
model from another; when the actual is near zero the forecast usually is
too, so ``the measure still involves division by a number close to zero'';
and it carries ``a heavier penalty when forecasts are low compared to when
forecasts are high'', so the symmetry is
nominal~\citep{mase-hyndman-koehler}. Neither measure can therefore rank
models on data that contain zeros. We report sMAPE
beside the scaled errors in Section~\ref{sec:accuracy}, with the points it
cannot score counted next to it, for two reasons: it lets our results be
read against prior work stated in that measure, and the disagreement
between its ordering and the scaled one is itself a finding
(Section~\ref{sec:ranking-flip}).

\paragraph{Scaled errors.} The mean absolute scaled error (MASE) divides
the out-of-sample absolute error by the in-sample mean absolute error of a
naive forecast. The root mean squared scaled error (RMSSE) is defined
analogously with squared errors, and with the naive root mean squared
error in the denominator, as Hyndman and Koehler
suggest~\citep{mase-hyndman-koehler}. The appeal of the family is that it
keeps what the percentage errors offer and drops what breaks them. A
scaled error is ``clearly independent of the scale of the data'', so
series of any magnitude can be pooled; it is undefined only ``when all
historical observations are equal'', so zeros in the test window do it no
harm, and among the measures Hyndman and Koehler examine ``only the MASE
can be used for these series due to the occurrence of infinite and
undefined values''~\citep{mase-hyndman-koehler}. It also reads directly: a
score below one means the forecast beat the naive benchmark on average,
and a score above one means it did not. The costs are three. The level of
the score depends on which naive forecast sits in the denominator, so
scaled errors from different studies are comparable only when the
denominator is the same. The scale is fixed on the history, so it assumes
the benchmark's in-sample errors represent the test window; with a
structural break between the two they ``may not be representative of the
errors that happen OOS''~\citep{eval-pitfalls-hewamalage}. And MASE is an
absolute-error measure, which on an intermittent series rewards a
forecast of zero, a problem the next paragraph takes up and the reason
RMSSE is reported beside it. Both are the primary measures here, in a form
fixed by three decisions.

First, the denominator is seasonal: the scale of series $i$ is the
in-sample mean absolute seasonal difference,
$Q_i = \operatorname{mean}_t |y^{(i)}_t - y^{(i)}_{t-m}|$, with its root
mean square counterpart for RMSSE, the form Athanasopoulos et al. use for
weekly data~\citep{temporal-hierarchies-2017}. Second, it is computed once
per series, on the history before the earliest forecast origin, so that it
is identical across folds and models and a change in the scale can never
be mistaken for a change in a model. Third, the seasonal period is one
year, $m = 52$ weeks, so the benchmark in the denominator is the value of
the same week a year earlier: the series carry an annual cycle
(Section~\ref{sec:datasets}), and the annual difference is the natural
unit of what a forecaster is asked to beat. Because the denominator is a
per-series constant shared by every model, none of these choices can
reorder models within a series; they set the level of the scores and how
series are weighted when their scores are pooled. Series whose annual
differences are all zero have no defined scale and are excluded before
sampling (Section~\ref{sec:datasets}).

\paragraph{Probabilistic scores.} A probabilistic forecast is a
predictive distribution rather than a number, here a set of quantiles,
and it is scored with proper scoring rules, the class under which a
forecaster ``maximizes the expected score for an observation drawn from
the distribution $F$ if he or she issues the probabilistic forecast
$F$''~\citep{gneiting-raftery-2007}. Propriety is the point of the class:
an improper score can be maximised by an essentially deterministic
forecast, as Gneiting and Raftery show, so a model scored on one gains by
hedging what it quotes, and a model scored on a proper rule does
not~\citep{gneiting-raftery-2007}. The rule used here is the continuous
ranked probability score (CRPS), the integral of the quantile score over
all levels~\citep{gneiting-raftery-2007}. It ``address[es] calibration
and sharpness simultaneously''~\citep{gneiting-calibration-2007}, and it
``can be reported in the same unit as the observations, and it
generalizes the absolute error to which it reduces if $F$ is a
deterministic forecast''~\citep{gneiting-raftery-2007}, so point and
probabilistic forecasts sit on one scale. Its costs follow from the same
facts. Because it is in the units of the series, a CRPS pooled across
series reflects their scale as much as the quality of the forecasts, so
it is read as a comparison between models on the same series and not as
a level. And because a model emits a finite set of quantiles, the
integral has to be approximated: on the nine-level grid
$\{0.1, \dots, 0.9\}$ we compute the pinball loss at each level and take
twice its mean, the standard grid
approximation~\citep{forecasting-theory-practice}, which assesses the
distribution only through those nine quantiles. Alongside the CRPS we
report the empirical coverage of the central 80\% interval, calibration
in the sense of ``the statistical consistency between the distributional
forecasts and the observations''~\citep{gneiting-calibration-2007}.
Coverage is easy to read and easy to reach: a forecaster can hit nominal
coverage with intervals that, in Gneiting and Raftery's example, collapse
to a point ``when the conditional predictive variance is
highest''~\citep{gneiting-raftery-2007}, so it is a check on the proper
score and not a ranking criterion. Not every model produces a predictive
distribution natively; quantiles obtained by a retrofit are labelled as
such, and models that produce point forecasts only are scored on the
point measures alone. Section~\ref{sec:accuracy} reads the coverage, and
Table~\ref{tab:full-metrics} reports the CRPS and pinball loss beside it.

\paragraph{What each measure rewards.} An error measure is also a
target. A model tuned or ranked on it is pushed towards whatever forecast
makes that measure smallest, and that forecast differs from one measure
to the next. Squared errors are smallest when the forecast is the mean of
what might happen; absolute errors are smallest when it is the median,
the value that is exceeded half the
time~\citep{forecasting-theory-practice,eval-pitfalls-hewamalage}. In
Kolassa's words, ``the forecast which minimizes (some estimator of) the
expected absolute error will estimate not the expected value of $f$, but
its median'', and the same holds for ``all accuracy measures that are
multiples of the MAD by a factor that does not depend on the forecast
itself'', MASE among them~\citep{kolassa-count-data-2016}. On most series
the mean and the median are close and the distinction does not matter.
On an intermittent series it does: once more than half the periods are
zero, the median is zero while the mean is not. Kolassa's example is
Poisson demand with a mean below $\log 2 \approx 0.69$, where the best
forecast under absolute error ``is 0, regardless of whether
$\lambda = 0.01$, $\lambda = 0.1$ or
$\lambda = 0.5$''~\citep{kolassa-count-data-2016}. An absolute-error
measure therefore gives its best score to a model that forecasts
nothing, which is of no use to anyone who has to act on the forecast.
That is why RMSSE, a squared-error measure aimed at the mean, is reported
beside MASE. The two are not interchangeable, and Kolassa's warning that
it ``usually makes no sense to evaluate a point forecast with multiple''
measures~\citep{forecasting-theory-practice} is a warning against
treating them so. We do not: each table names the target its measure
rewards, the two are never averaged, and where they disagree the
disagreement is the finding. The proper scores stand apart from this
choice: a proper scoring rule is minimised by the full predictive
distribution rather than by any one summary of it, which is why the CRPS
is read beside both point measures and not in place of either.

\subsection{The ranking flip}
\label{sec:ranking-flip}
That measures rank methods differently has been known for as long as
they have been compared: ``the performance (accuracy) of different
methods depends upon the accuracy measure
used''~\citep{makridakis-smape-1993}, and even in very large comparisons,
where the correlation between two orderings is high, individual methods
can move many places between them~\citep{m4-competition-2020}. The
reason follows from the previous subsection. Each measure rewards a
different forecast, so two models that are equally good by one measure
are not equally good by another, and the gap between the two orderings
is widest where the measures disagree most, which is on series that
contain zeros. There a percentage error contributes the same fixed
penalty at every zero actual whatever the forecast and penalises low
forecasts more heavily than high ones, while a scaled absolute error
does neither, so a model that forecasts low on those periods and one
that does not trade places when the measure changes. On series without
zeros the two orderings largely agree, and pooling both kinds dilutes
the effect until it is hard to see. This study shows the same thing:
Section~\ref{sec:accuracy} scores the same forecasts on the intermittent
series of the sample under both measures, and most of the models change
position, in the direction the theory predicts.

\subsection{Metric-selection rule}
\label{sec:metric-rule}

Each measure below is chosen because of a specific failure described above, not by convention or taste. The paper uses this rule for its own results and recommends it for others.

\begin{itemize}
    \item \textbf{Point forecasts}, on every series and on intermittent
    ones above all, are scored with MASE and RMSSE, with a shared
    per-series denominator fixed before the first origin, and never with a
    percentage error. Both scaled measures are reported because they
    reward different forecasts: a decision that turns on the average
    outcome reads RMSSE, one that turns on the typical outcome reads MASE.
    sMAPE appears only so that the results can be read against earlier
    work, with its undefined points counted beside it.
  \item \textbf{A probabilistic requirement} takes a proper scoring rule,
    the CRPS here, together with the empirical coverage of the interval the
    decision uses. Coverage is reported to show calibration, not to rank.
  \item \textbf{Aggregation level} is chosen before the measure, because
    intermittency is a property of the level: ``the series become
    non-intermittent with aggregation along any
    dimension''~\citep{kolassa-count-data-2016}. The panel is scored at one
    level, market by subcategory, and the rule would be re-applied at any
    other.
  \item \textbf{The naive and seasonal naive baselines} are scored under
    every measure, since ``it is always important to compare models
    against the right and the simplest benchmarks such as the na\"{\i}ve and the
    seasonal na\"{\i}ve''~\citep{eval-pitfalls-hewamalage}, and a measure under
    which a
    method fails to beat them says more about the method than the measure.
\end{itemize}

\subsection{Statistical testing protocol}
\label{sec:testing-protocol}

A benchmark table gives one number per model, and a number on its own
says nothing about how far it would move on another sample of series.
The habit of stopping there is old: ``almost without exception, point
estimates of forecast accuracy are examined, with no attempt to assess
their sampling uncertainty''~\citep{diebold-mariano-1995}. Every
comparison in this paper is therefore accompanied by a test. Three are
used, a pairwise test on the loss difference between two models, a rank
test across all of them, and a second post-hoc that does not depend on
which models are in the roster, and the form of each follows from how
the data are structured.

\paragraph{The unit of analysis is the series.} Each series contributes one
loss per model and horizon: the mean of its scaled error over the five
origins and the three repeats. Successive origins overlap, so the losses of
one series at different origins are dependent; averaging them within the
series removes that dependence from every test rather than modelling it.
Repeats measure the same forecast three times and are averaged for the same
reason. The tests then see a matrix of 1{,}000 series by 17 models per
horizon, which is Dem\v{s}ar's block design with the series in the role of the
dataset~\citep{demsar-2006}, and the aggregation the M4
organisers adopted so that every series counts once~\citep{m4-competition-2020}.

\paragraph{Pairwise: a Diebold--Mariano test on the per-series loss
differential.} For two models the null hypothesis is that the expected
scaled loss is equal, which is ``equivalent to the null hypothesis that the
population mean of the loss-differential series is
0''~\citep{diebold-mariano-1995}; the test needs neither a quadratic loss
nor Gaussian errors, and the loss here is the scaled absolute error itself.
The differential is indexed by series, not by time, so the autocovariance
terms that guard the time-indexed test against overlapping windows do not
arise, and neither does the small-sample size distortion that grows with
the horizon and that the Harvey--Leybourne--Newbold modification
corrects~\citep{harvey-leybourne-newbold-1997}. What does arise is
dependence across series. The 1{,}000 series are 124 subcategories observed
in up to 64 markets, and a national shock to one product moves every
market's differential together; treating those series as independent would
overstate the evidence, exactly the caveat the M5 organisers recorded for
their hierarchical series, whose test ``assumes that the forecasts under
comparison are independent''~\citep{m5-accuracy-2022}. The variance of the
mean differential is therefore estimated with a cluster-robust sandwich
over subcategories, and the statistic is referred to a $t$ distribution
with 123 degrees of freedom. The test remains what Diebold says it is, a
comparison of the realised forecasts on this panel and not a verdict on
which model is correctly specified~\citep{diebold-twenty-years-later}.
The $p$-values are left uncorrected, so that a reader can apply any
adjustment; a pair is called separated at $\alpha = 0.05$.
Section~\ref{sec:significance} reports the pairs the argument rests on, and
the $p$-value of every pair is released with the results
(Appendix~\ref{app:tables}).

\paragraph{Across models: Friedman with two post-hocs.} The omnibus test is
Friedman's, on the per-series ranks of the 17 models, with the Nemenyi
post-hoc and the critical-difference diagram that Dem\v{s}ar
recommends~\citep{demsar-2006}: two models differ if their mean ranks
differ by more than $\mathrm{CD} = q_\alpha \sqrt{k(k+1)/(6N)}$, which for
$k = 17$ models and $N = 1{,}000$ series is 0.781 rank positions. Two
qualifications govern how those results are read. With this many series
the critical difference is small and the omnibus rejection is nearly
automatic --- ``with a very high number of series, the CD is usually very
low, producing significant results for even small differences between
models''~\citep{eval-pitfalls-hewamalage} --- so the informative output is
the cliques, not the $p$-value of the omnibus test. And the mean-rank
post-hoc has a flaw that is not cosmetic: ``the outcome of the mean-ranks
test depends on the pool of algorithms originally included in the
experiment''~\citep{benavoli-2016}, so that adding or removing a weak model
can change whether two unrelated strong models are declared different.
Following Benavoli, Corani and Mangili~\citep{benavoli-2016}, every pair is
also tested with the Wilcoxon signed-rank test, which does not depend on
the pool, and family-wise error over the 136 pairs is controlled by Holm's
step-down procedure as Dem\v{s}ar and Garc\'{\i}a and Herrera
describe~\citep{demsar-2006,garcia-herrera-2008}, a correction more
powerful than Nemenyi's single-step one. Both post-hocs are reported, and
every disagreement between them is listed.

\paragraph{What the tests assume, and what they do not.} The rank tests
treat the series as independent blocks, and the subcategory structure that
the pairwise test clusters on is a departure from that; the two families of
test therefore bracket the evidence, the clustered pairwise test being the
conservative one. Every test is run per horizon and never pooled across
horizons, since the losses at four and at thirteen weeks are two
measurements of the same series. Bootstrap intervals on per-series skill
against the seasonal naive are computed alongside and released with the
analysis. All tests use $\alpha = 0.05$, and Section~\ref{sec:significance}
reports which differences are not significant, since in this benchmark
those pairs carry the argument.

\section{Experimental Design}
\label{sec:arena}

\subsection{The panel}
\label{sec:datasets}

The benchmark runs on weekly retail scanner data licensed from SPINS, a United
States consumer-packaged-goods measurement firm that aggregates point-of-sale
records from natural, specialty, regional and conventional retailers into one
reporting frame and attributes every item against a common product
taxonomy.\footnote{\url{https://www.spins.com/}. Channel definitions follow
SPINS's own glossary, under which the multi-outlet channel combines
conventional grocery, drug, mass-merchandise, dollar and military outlets:
\url{https://www.spins.com/cpg-learning-center/glossary/mulo-channel/}.} From
that frame we take one slice: the conventional multi-outlet channel at market
level, with items rolled up to the subcategory, the lowest of the three
levels of the SPINS product hierarchy in the export (department, category,
subcategory). We hold the panel at that single channel and geography level
rather than pooling everything the export offers: census regions aggregate
markets and the food channel is a subset of multi-outlet, so a wider scope
would count the same sales more than once and mix series at different levels
of aggregation in one sample. A few series split a subcategory further by
product attribute (conventional, organic, natural, specialty and wellness);
their sales are also contained in the subcategory series of the same market,
but they share its subcategory and therefore its cluster in the tests of
Section~\ref{sec:testing-protocol}.

A series is a (product, market) pair and the measure is weekly dollar
sales, where a product is a SPINS subcategory or, for a few, a subcategory
split by product attribute. The panel spans 2022-01-09 to 2026-06-14, or 232
weekly observations end to end, and contains 7{,}473 such pairs: 155 products
(116 subcategories and 39 attribute splits) across 64 markets.
The domain is narrow. Of the 116 subcategories, 114 are fresh produce
(berries, apples, tomatoes, onions, salads and the like) and the remaining two
are shelf-stable rice and grains. Every result reported below is therefore a
result about weekly produce demand at market level;
Section~\ref{sec:crossover} discusses the limit.

The data are not public. They come from a commercial SPINS subscription that Junction~AI\ holds for Cultivate~IQ, its demand-forecasting product. The panel itself therefore cannot be released alongside the code. What is released is everything needed to check the results and rebuild the extract: the identifiers of the sampled series, the per-series metrics and timings, and the scope filters, sampling configuration and seeds, so that a reader holding the same subscription can reconstruct the panel exactly.

Of the 7{,}473 series, 7{,}139 (95.5\%) pass the three eligibility checks of
the protocol in Section~\ref{sec:protocol}: at least 104 training weeks at the
earliest forecast origin, coverage of the evaluation span, and a non-zero
seasonal denominator, without which the scaled error cannot be computed. The
156-week floor of Section~\ref{sec:preprocessing} leaves a pool of 7{,}125
series, and that pool is used in two experiments. The main comparison runs
all seventeen models on a fixed sample of 1{,}000 series drawn from the pool,
which keeps a comparison of every model under one protocol feasible on a
single node (Section~\ref{sec:execution}). The scaling experiment then runs
four representative models over nested samples of 500, 1{,}000, 2{,}000 and
4{,}000 series from the same pool, the 1{,}000-series rung being the main
sample itself. It serves two purposes: to check whether 1{,}000 series is
enough to compare the models, and to measure how accuracy, processing time
and cost change as the number of series grows (Section~\ref{sec:scaling}).

Every sample is drawn the same way. The pool is stratified jointly by
total-volume decile and by zero-share bin, with proportional allocation and
largest-remainder rounding, then a seeded draw inside each stratum.
Stratifying on volume alone would have produced samples dominated by dense,
high-revenue series and would have understated exactly the intermittency that
separates metrics in Section~\ref{sec:accuracy}. The samples are nested, so
each contains every smaller one, and the main sample reaches 124 of the 155
products (115 of the 116 subcategories) and all 64 markets. Each sample is
frozen and versioned by a hash of the sampling configuration, so every model
sees the same series whichever job it was run in (the families were run as
separate jobs, called tiers below).

Table~\ref{tab:dataset} profiles the pool and every sample, and they agree on
every row. Two features drive later results. The series are long relative to
their seasonal period, a median of 232 weeks against an annual cycle of 52,
so local models have enough history to estimate seasonality directly. And
intermittency is present but concentrated: about 6\% of series have a zero
share of at least 0.05, which is why the metric-sensitivity result of
Section~\ref{sec:accuracy} is reported on the intermittent stratum rather
than on the pooled sample, where it is too diluted to detect.

\begingroup\small
\begin{table}[htbp]
\centering
\caption{Profile of the eligible pool and of the samples drawn from it. The
  1{,}000-series sample is the one used in the main comparison; all five
  sizes are used in the scaling experiment. Sales are weekly dollar sales.}
\label{tab:dataset}
\begin{tabular}{lrrrrr}
\toprule
 & pool & 500 & 1,000 & 2,000 & 4,000 \\
\midrule
series & 7,125 & 500 & 1,000 & 2,000 & 4,000 \\
products & 151 & 119 & 124 & 136 & 145 \\
markets & 64 & 64 & 64 & 64 & 64 \\
weeks per series (median) & 232 & 232 & 232 & 232 & 232 \\
weeks per series (min) & 156 & 176 & 156 & 156 & 156 \\
series with any zero week & 9.7\% & 9.8\% & 10.0\% & 9.4\% & 9.6\% \\
zero share $\geq 0.05$ & 5.8\% & 5.6\% & 5.9\% & 5.8\% & 5.8\% \\
zero share (max) & 0.926 & 0.926 & 0.926 & 0.926 & 0.926 \\
median weekly sales (\$) & 27,405 & 27,466 & 27,416 & 27,522 & 27,483 \\
\bottomrule
\end{tabular}
\end{table}

\endgroup

\subsection{Preprocessing}
\label{sec:preprocessing}

The panel distinguishes two kinds of absence that must be kept apart. A
week the export omits for a series that is otherwise
reporting is an observed zero: the product was on shelf and sold nothing. A
week present in the export with a null measure is genuinely unknown. Only the
second kind is imputed.

Unknown weeks are bridged once, centrally, by linear interpolation between
known neighbours, and the same imputed frame is handed to every model. Leaving
imputation to the adapters would have confounded model and imputation
effects. Leading gaps
are left in place, since there is nothing to interpolate between and filling
them invents history the model would then learn from. Trailing gaps are carried
forward rather than interpolated, because the training frame has to reach the
forecast origin: a model anchored on an earlier week forecasts the wrong
weeks entirely, and that failure is silent in the error metrics. Actuals used
for scoring are never imputed; a missing actual drops the point from every
metric that would have consumed it.

A series is eligible for sampling only with at least 156 observed weeks, three
years, so that every sampled series has at least two years of history at the
earliest origin and covers the full evaluation span with a margin. Beyond
this we deliberately do not deseasonalise, do not
log-transform, do not remove outliers, and do not winsorise. Each of those is a
modelling decision that some methods make internally and others do not, and
applying them upstream would advantage the methods whose assumptions they
happen to match.

\subsection{Model roster}
\label{sec:roster-choices}

Table~\ref{tab:roster} lists the roster: 17 models, three families of five
and two naive baselines, with the implementation and version behind each
result, the tuning each model received (search ranges in
Table~\ref{tab:search-spaces}), and, for the zero-shot models, the exact
checkpoint loaded. The local family comprises AutoARIMA and AutoETS, the
automatic selectors of Hyndman and
Khandakar~\citep{autoarima-hyndman-khandakar}, and AutoTheta, an automatic
form of the Theta method~\citep{theta-assimakopoulos-2000}, all three as
implemented in \texttt{statsforecast}, together with
Prophet~\citep{prophet-taylor-letham} and a per-series
LightGBM~\citep{lightgbm-ke}. The global family comprises LightGBM fit across
series, TFT~\citep{tft}, PatchTST~\citep{patchtst}, N-HiTS~\citep{nhits} and
DLinear~\citep{dlinear}. The foundation family comprises
Chronos-2~\citep{chronos-2}, TimesFM-2.5~\citep{timesfm,timesfm-2-5-card},
Toto~\citep{toto-observability}, TabPFN-TS~\citep{tabpfn-ts} and
TTM~\citep{ttm-granite}, all evaluated zero-shot.

\begin{table}[htbp]
\centering
\caption{Model roster: implementation, version and tuning treatment. Tuned
  models received 20 Optuna trials; their search ranges and selected values
  are in Table~\ref{tab:search-spaces}.}
\label{tab:roster}
\small
\begin{tabular}{@{}lllp{0.42\linewidth}@{}}
\toprule
model & package & version & tuning / checkpoint \\
\midrule
\multicolumn{4}{@{}l}{\emph{Baselines}} \\
Naive & statsforecast & 2.1.1 & none \\
Seasonal naive & statsforecast & 2.1.1 & none \\
\midrule
\multicolumn{4}{@{}l}{\emph{Local}} \\
AutoARIMA & statsforecast & 2.1.1 & internal selection \\
AutoETS & statsforecast & 2.1.1 & internal selection \\
AutoTheta & statsforecast & 2.1.1 & internal selection \\
Prophet & prophet & 1.4.0 & 20 trials \\
LightGBM-local & lightgbm & 4.7.0 & 20 trials \\
\midrule
\multicolumn{4}{@{}l}{\emph{Global}} \\
LightGBM-global & lightgbm & 4.7.0 & 20 trials \\
TFT & neuralforecast & 3.2.1 & 20 trials \\
PatchTST & neuralforecast & 3.2.1 & 20 trials \\
N-HiTS & neuralforecast & 3.2.1 & 20 trials \\
DLinear & neuralforecast & 3.2.1 & 20 trials \\
\midrule
\multicolumn{4}{@{}l}{\emph{Foundation (zero-shot)}} \\
Chronos-2 & chronos & 2.3.1 & {\footnotesize\texttt{amazon/chronos-2}} \\
TimesFM-2.5 & timesfm & 2.0.2 & {\footnotesize\texttt{google/timesfm-2.5-200m-pytorch}} \\
Toto & toto & 0.2.0 & {\footnotesize\texttt{Datadog/Toto-Open-Base-1.0}} \\
TabPFN-TS & tabpfn-time-series & 1.2.0 & {\footnotesize\texttt{tabpfn-v2-regressor}} \\
TTM & tsfm\_public & 0.3.8 & {\footnotesize\texttt{ibm-granite/granite-timeseries-ttm-r2}} \\
\bottomrule
\end{tabular}
\end{table}

Four roster choices need explanation. LightGBM appears twice, locally and
globally scoped, as a paired ablation: same algorithm, same search space and
tuning budget, scope as the only free variable. It is a direct test of
whether cross-series learning helps or whether an apparent global-model
advantage is really just gradient boosting. Prophet is included as a widely
used default rather than as a competitive contender. It also shows that cost
varies within a family and not only between families: its per-series Stan
fit makes it costlier than AutoETS and AutoTheta but far cheaper than
AutoARIMA. DLinear is the cost control: a linear model that is cheap to
train and has matched Transformers on standard long-horizon
benchmarks~\citep{dlinear}. TabPFN-TS is the contamination control, its
backbone pretrained on synthetic tabular data only and therefore unable to
have seen any evaluation series by construction.

\subsection{Contamination audit}
\label{sec:contamination}

A zero-shot result means something only if the model has not seen the
evaluation data. Meyer et al.~\citep{leakage-meyer} distinguish two ways this
can fail: direct leakage, where the evaluation series themselves are in the
pretraining corpus, and indirect leakage, where the corpus holds other series
that overlap the evaluation period and share its drivers.
Table~\ref{tab:contamination} lists what the documentation of each zero-shot
model states about its pretraining data.

\begin{table}[htbp]
\centering
\caption{Real data in the pretraining corpus of each zero-shot model, and the
  date its checkpoint (Table~\ref{tab:roster}) was published. All but
  TabPFN-TS also use synthetic series. The first scored week is 2025-11-30.}
\label{tab:contamination}
\small
\begin{tabular}{@{}l>{\raggedright\arraybackslash}p{0.58\linewidth}l@{}}
\toprule
model & real data in pretraining & published \\
\midrule
Chronos-2 & Chronos and GIFT-Eval collections, GIFT-Eval test portions
  excluded~\citep{chronos-2} & 2025-10-30 \\
TimesFM-2.5 & GIFT-Eval collection, Wikimedia pageviews to November 2023,
  Google Trends to 2022~\citep{timesfm-2-5-card} & 2025-09-02 \\
Toto & Datadog observability metrics, GIFT-Eval and Chronos
  collections~\citep{toto-observability} & 2025-05-20 \\
TTM & public Monash-style collections (energy, weather, traffic and
  similar)~\citep{ttm-r2-card} & 2024-10-08 \\
TabPFN-TS & none; synthetic tabular data
  only~\citep{tabpfn-v2-nature,tabpfn-ts} & 2025-01-05 \\
\bottomrule
\end{tabular}
\end{table}

Direct leakage is ruled out on two grounds. The panel is a licensed SPINS
extract that has never been published (Section~\ref{sec:datasets}), so it
cannot be in a corpus assembled from public archives; and every checkpoint
was published before the first week we score, so the evaluation actuals did
not exist when any of the models was trained. Indirect leakage cannot be
ruled out the same way: at least two corpora, TimesFM's web and search data
and Toto's telemetry, contain series from 2022--2023, which lies inside our
training history. Two results bound what it could be worth
(Section~\ref{sec:accuracy}). AutoARIMA, which sees no series other than the
one it forecasts, lands within 0.008 MASE of Chronos-2 at both horizons, and
TabPFN-TS, which has never seen a real series, trails Chronos-2 by only 0.034
and 0.031. Whatever real-data pretraining adds on this panel, leakage
included, is no larger than that gap.

\subsection{Evaluation protocol}
\label{sec:protocol}

Models are evaluated on a rolling origin with an expanding training window,
the setup also called time-series cross-validation~\citep{eval-pitfalls-hewamalage}.
There are five forecast origins, four weeks apart, from 2025-11-23 to
2026-03-15, and each origin is forecast at two horizons, four weeks and
thirteen weeks, so that the scored actuals run from 2025-11-30 to 2026-06-14.
The training window always starts at the beginning of a series' history and
holds at least 104 weeks, so even the earliest origin has two years of
history behind it. The window expands rather than slides because the series
are long relative to their seasonal period, and dropping early history to
keep the window fixed would weaken the seasonal estimates for no gain.

Because the origin step (four weeks) is shorter than the longer horizon
(thirteen weeks), the test windows of successive origins overlap. This uses
the available history more efficiently, but it makes the losses of one series
at successive origins dependent, so no test in this paper treats origins as
observations: every series contributes one loss per horizon, averaged over
its origins and repeats, and the series is the unit of analysis
(Section~\ref{sec:testing-protocol}).

Every (model, origin, horizon) combination is run three times, with seeds
derived from a fixed master seed of 42. The repeats stabilise the timing
measurements and expose non-determinism in the stochastic models; they are
not additional evidence about accuracy, and they are not summed in the cost
figures (Section~\ref{sec:cost-instrumentation}).

\subsection{Tuning-budget parity}
\label{sec:tuning}

Every model that exposes a search space receives the same budget of 20
Optuna trials~\citep{optuna-akiba-2019}. The objective is mean MASE on a
validation split taken before the first forecast origin, and a trial that
returns a non-finite score is pruned rather than allowed to steer the search.
Seven models qualify: LightGBM in its local and global configurations,
Prophet, TFT, PatchTST, N-HiTS and DLinear. The budget is counted in trials
rather than in wall-clock time, so Prophet's three hyperparameters get the
same search as TFT's five; an equal time budget would instead give the cheap
models hundreds of trials and the expensive ones two. Equal budgets matter
because tuning alone can reorder models whose errors are close: Brigato et
al.~\citep{no-champions-brigato} report a 15\% gain for one model from
tuning alone. All 140 trials (seven models, 20 trials each) completed without error and are released with
the results.

The other ten models receive no trials. The five foundation models are
evaluated strictly zero-shot, which is how they are deployed. The two naive
baselines have nothing to tune, and AutoARIMA, AutoETS and AutoTheta expose
no hyperparameters to the harness but are not untuned: each selects its own
order and parameters at fit time, a search that is not counted against the
budget. Budget parity is therefore parity of \emph{external} search, not a
claim that every model received the same total search.

Tuning moved the trained models substantially: median MASE at four weeks
improved by 18\% for PatchTST and DLinear and by 12\% for N-HiTS over
library defaults, enough to change the ranking within the global family. One limit of the search should be noted. Four models selected a value at or
next to the edge of its range (N-HiTS at the \texttt{max\_steps} ceiling,
PatchTST at the learning-rate floor, LightGBM-global at the learning-rate
ceiling and LightGBM-local at its floor;
Table~\ref{tab:search-spaces}), so a wider search might lower their error,
though it would also raise their cost.

\subsection{Execution environment}
\label{sec:execution}

Every measurement in this paper was produced on a single node of one fixed
configuration: a Databricks node of type Standard\_NC8as\_T4\_v3 (eight
vCPUs, 56~GB of memory and one NVIDIA Tesla T4 with 16~GB) running Databricks
Runtime 17.3 LTS ML with torch 2.10.0. This is what makes the cost axis
possible. Compute times are comparable across models only when the models ran
on the same hardware under the same load, and a single node with nothing else
running on it is the simplest way to guarantee that; times gathered across a
cluster would carry the scheduler's decisions along with the model's cost.
Each model and origin also runs in a fresh process, so no model's memory use
can affect the timing of the next. The node definition is released with the code, so the same machine can be
recreated.

The benchmark therefore uses no distributed execution: no Spark
parallelism~\citep{spark-sql-sigmod15}, no distributed fitting and no worker
beyond the driver. The platform supplies the GPU runtime and the storage that
holds the frozen samples and the results. How a run's wall clock falls as
workers are added is a property of the orchestration rather than of the
model, and is out of scope here; the scaling that is a property of the model,
the number of series it is run over, is measured on the same node
configuration in Section~\ref{sec:scaling}.

\subsection{Cost instrumentation and reproducibility}
\label{sec:cost-instrumentation}

Cost is reported as compute time on the node of Section~\ref{sec:execution},
in \textbf{compute-seconds per 1{,}000 series}: the time to fit a model once
and predict once over 1{,}000 series. Two conventions make this number mean what it
appears to mean. First, each horizon is charged one fit. For thirteen of the
seventeen models one fit serves both horizons, so the figure is the same in
both columns; the four neural global models fix the horizon when they are
built and are refitted for each, so each horizon is charged its own fit.
Second, the reported figure is the median over the origins and repeats of
Section~\ref{sec:protocol}, not their sum. The repeats the same work to steady the
timing, and a sum over origins would report what the benchmark cost rather
than what running the model once costs. Alongside the absolute figure we report each model as a multiple of
the cheapest model in the roster; the absolute seconds are specific to the
node of Section~\ref{sec:execution}, while the ratios are the more transferable quantity and carry the argument.

Each measurement also records peak GPU and resident memory, the parameter
count where defined, the device and the tuning budget. All 510 timing
records of the main run (17 models, five origins, two horizons and three
repeats) completed without error. Every model was run with the package
version and, for the foundation models, the checkpoint listed in
Table~\ref{tab:roster}.

Two conditions apply to these figures. First, each tier was measured in its
own cluster session, and node allocation shifts all timings in a session by
a common factor rather than by random scatter; the differences the argument
rests on, ratios in the hundreds to thousands, are far larger than that
shift. Second, the results are reproducible from configuration and seed up
to floating-point non-determinism in the multi-threaded learners, not bit for
bit, since LightGBM's multi-threaded histogram construction is not
deterministic across runs.

\section{Results}
\label{sec:contest}

This subsection compares the seventeen models on the 1{,}000 series of the
main comparison: on point accuracy, on the calibration of their prediction
intervals and, on the intermittent series, on how far the ranking depends on
the error measure. Table~\ref{tab:main-accuracy} gives median MASE, RMSSE and
sMAPE by model and horizon, and Figure~\ref{fig:errdist} the per-series MASE
distribution behind each median. The discussion leads with MASE, scored under
the rule of Section~\ref{sec:metric-rule}. Medians are used rather than means
because MASE is a ratio whose denominator becomes small on low-variability
series, and a handful of such series dominate any mean.

\subsection{Accuracy and calibration}
\label{sec:accuracy}

This subsection compares the seventeen models on the 1{,}000 series of the
main comparison in three steps: point accuracy, the quality of the
prediction intervals and, on the intermittent series, how far the ranking
depends on the error measure. The discussion leads with MASE, scored under
the rule of Section~\ref{sec:metric-rule}. Medians are used rather than
means because MASE is a ratio whose denominator becomes small on
low-variability series, and a handful of such series dominate any mean.

\begingroup\footnotesize
\begin{table}[htbp]
\centering
\caption{Median accuracy by model and horizon over the 1{,}000 series of the main comparison. The lowest value in each column is in bold; sMAPE is in percent.}
\label{tab:main-accuracy}
\small
\begin{tabular}{@{}lrrrrrr@{}}
\toprule
 & \multicolumn{2}{c}{MASE} & \multicolumn{2}{c}{RMSSE} & \multicolumn{2}{c}{sMAPE} \\
\cmidrule(lr){2-3}\cmidrule(lr){4-5}\cmidrule(l){6-7}
model & $h=4$ & $h=13$ & $h=4$ & $h=13$ & $h=4$ & $h=13$ \\
\midrule
\multicolumn{7}{@{}l}{\emph{Baselines}} \\
Naive & 0.682 & 0.912 & 0.614 & 0.855 & 12.31 & 15.26 \\
Seasonal naive & 0.972 & 1.036 & 0.841 & 0.965 & 17.11 & 17.70 \\
\midrule
\multicolumn{7}{@{}l}{\emph{Local}} \\
AutoARIMA & 0.617 & 0.770 & \textbf{0.552} & 0.728 & \textbf{11.09} & 12.99 \\
AutoETS & 0.675 & 0.872 & 0.601 & 0.819 & 11.94 & 14.17 \\
AutoTheta & 0.651 & 0.799 & 0.580 & 0.752 & 11.63 & 13.38 \\
Prophet & 0.775 & 0.845 & 0.663 & 0.771 & 13.44 & 14.05 \\
LightGBM-local & 0.675 & 0.840 & 0.603 & 0.784 & 11.98 & 13.75 \\
\midrule
\multicolumn{7}{@{}l}{\emph{Global}} \\
LightGBM-global & 0.735 & 0.933 & 0.648 & 0.856 & 12.69 & 15.38 \\
TFT & 0.659 & 0.818 & 0.594 & 0.766 & 12.01 & 13.56 \\
PatchTST & 0.811 & 0.947 & 0.704 & 0.875 & 14.34 & 16.30 \\
N-HiTS & 0.623 & 0.783 & 0.553 & 0.740 & 11.31 & 12.97 \\
DLinear & 0.689 & 0.835 & 0.613 & 0.784 & 12.19 & 13.80 \\
\midrule
\multicolumn{7}{@{}l}{\emph{Foundation (zero-shot)}} \\
Chronos-2 & \textbf{0.610} & 0.767 & \textbf{0.552} & 0.735 & 11.36 & 13.18 \\
TimesFM-2.5 & 0.616 & \textbf{0.748} & 0.557 & \textbf{0.717} & 11.24 & \textbf{12.51} \\
Toto & 0.652 & 0.845 & 0.591 & 0.809 & 12.10 & 14.33 \\
TabPFN-TS & 0.644 & 0.798 & 0.578 & 0.755 & 11.63 & 13.68 \\
TTM & 0.733 & 0.890 & 0.643 & 0.819 & 13.07 & 14.55 \\
\bottomrule
\end{tabular}
\end{table}

\endgroup

\paragraph{Median accuracy} Table~\ref{tab:main-accuracy} gives median MASE,
RMSSE and sMAPE by model and horizon. Four models lead at four weeks,
separated by 0.013 MASE end to end: Chronos-2 (0.610), TimesFM-2.5 (0.616),
AutoARIMA (0.617) and N-HiTS (0.623), with the next model, TabPFN-TS, at
0.644. The same four have the lowest medians at thirteen weeks, with the top
two exchanging places: TimesFM-2.5 (0.748), Chronos-2 (0.767), AutoARIMA
(0.770) and N-HiTS (0.783). Section~\ref{sec:significance} shows that the
ordering within the four is not significant at four weeks, and that at
thirteen weeks N-HiTS separates from TimesFM-2.5 while the other three remain
indistinguishable. RMSSE and sMAPE pick out the
same four leaders at both horizons, and the same two models at the bottom.
That the leaders come from three different families, foundation, local and
global, is the central accuracy finding.

Three further results follow from the table. First, the naive random walk is
a much stronger baseline on this panel than the seasonal naive (0.682
against 0.972 MASE at four weeks). At four weeks it beats six of the sixteen
other models, five forecasting methods and the seasonal naive; at thirteen
weeks it beats three. The series of this panel are seasonal, but their
week-to-week persistence is stronger: in 83\% of them the previous week is
closer to the current one than the same week a year earlier. A forecast
that copies last year therefore loses to one that copies last week, and
judged against the seasonal naive alone every model would look stronger
than it is. Second, the four neural global models divide sharply rather
than failing as a block. N-HiTS is among the leaders at both horizons; TFT
(0.659 and 0.818) beats the random walk without reaching them; DLinear is
slightly behind the random walk at four weeks (0.689 against 0.682) and well
ahead of it at thirteen (0.835 against 0.912); PatchTST (0.811 and 0.947) is
the weakest model after the seasonal naive at both horizons. From N-HiTS to
PatchTST they span 0.188 MASE at four weeks, nearly the whole 0.201 range of
the fifteen forecasting methods, so results reported for ``deep learning''
as a single category average over most of the differences that matter.
Third, the LightGBM pair answers the question it was included to answer: on
this panel the same algorithm scoped locally beats the same algorithm scoped
globally at both horizons (0.675 against 0.735 at four weeks, 0.840 against
0.933 at thirteen). This is consistent with each series carrying enough
history, a median of close to four years before the first origin, to be
estimated on its own. That N-HiTS leads where global LightGBM does not
suggests that the architecture matters more than the scope. Both are
findings on one panel; Section~\ref{sec:scaling} tests how the global models
respond to panel size using N-HiTS and DLinear.

\begin{figure}[htbp]
  \centering
  \includegraphics[width=\linewidth]{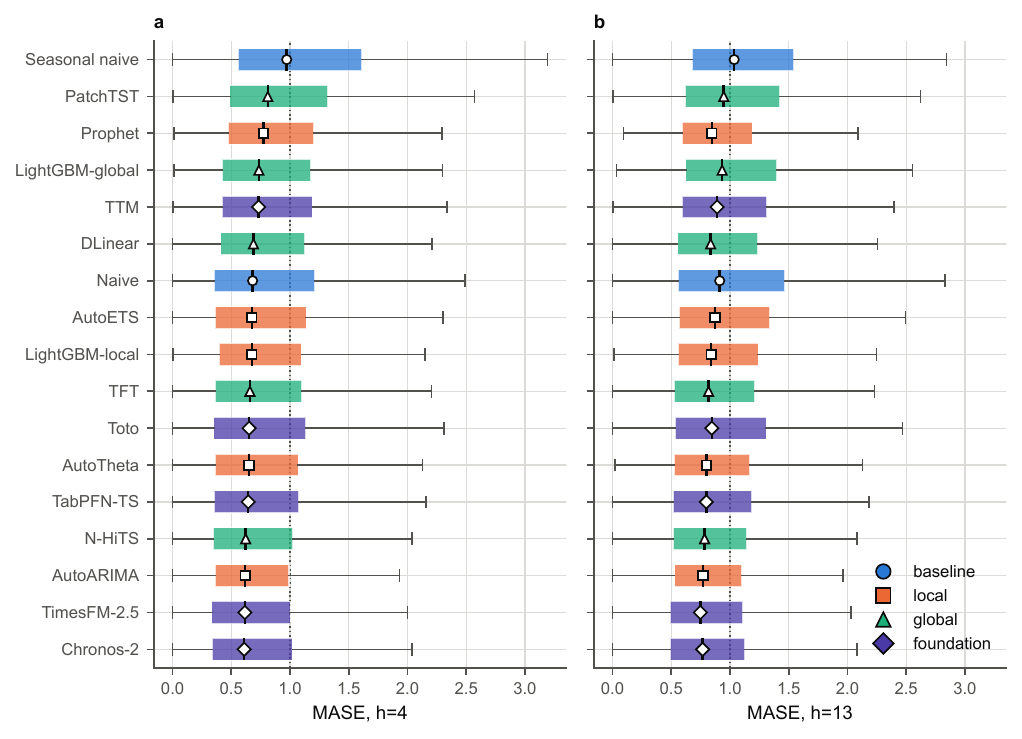}
  \caption{Per-series MASE distribution by model over the 1{,}000 series of
    the main comparison, at the four-week (a) and thirteen-week (b) horizons.
    Both panels share an axis, so the widths are comparable across horizons.
    The dotted line marks parity with the scaling baseline, and the marker on
    each median identifies the model family.}
  \label{fig:errdist}
\end{figure}

\paragraph{Per-series distributions} Figure~\ref{fig:errdist} shows the
distribution behind each median of Table~\ref{tab:main-accuracy}; the line
inside each box is the table's MASE value, and the models are ordered by it
at four weeks. The spread within any one model is far larger than the gaps
between models. At four weeks the interquartile range runs from 0.63 to 0.86
MASE for every model except the seasonal naive (1.06), against the 0.013
that separates the four leaders, and even for the leaders about a quarter of
series--origin pairs have a MASE above one, an error larger than the
in-sample seasonal-naive scale. The medians therefore rank the models on the
typical series, not on how often one beats another. Series by series, each
of the four leaders beats each of the others on between 48\% and 51\% of
series--origin pairs at four weeks; Chronos-2, first on the median, wins
fewer than half of its comparisons with the other three. Two models look
different in the figure than in the table. AutoARIMA, level with the other
leaders on the median, has the narrowest box and the lowest 90th percentile
at both horizons (1.49 and 1.57), so its errors are the most consistent of
the four. The random walk, eleventh on the median at four weeks, has one of
the widest boxes and a long upper tail: a third of its series--origin pairs
exceed a MASE of one.

\paragraph{Prediction intervals} Fifteen of the seventeen models produce
intervals; the two LightGBM configurations produce point forecasts only. The
intervals come from three sources: the statistical models derive them from
their fitted error model (Prophet by simulation), the four neural global
models are trained on a multi-quantile loss, and the foundation models
output quantiles directly. Ranked by the CRPS, which scores the whole
predictive distribution (Table~\ref{tab:full-metrics} in the appendix), the
leaders largely match the MASE leaders: Chronos-2,
TimesFM-2.5 and N-HiTS are the top three at both horizons, TabPFN-TS is
fourth, and AutoARIMA is fifth at four weeks and sixth at thirteen. The
seasonal naive is last or second to last on both measures. The random walk
falls further on the CRPS than on MASE, from tenth of the fifteen to
fourteenth at four weeks, because the CRPS charges for the width of the
interval as well as for its location.

\begin{figure}[htbp]
  \centering
  \includegraphics[width=0.86\linewidth]{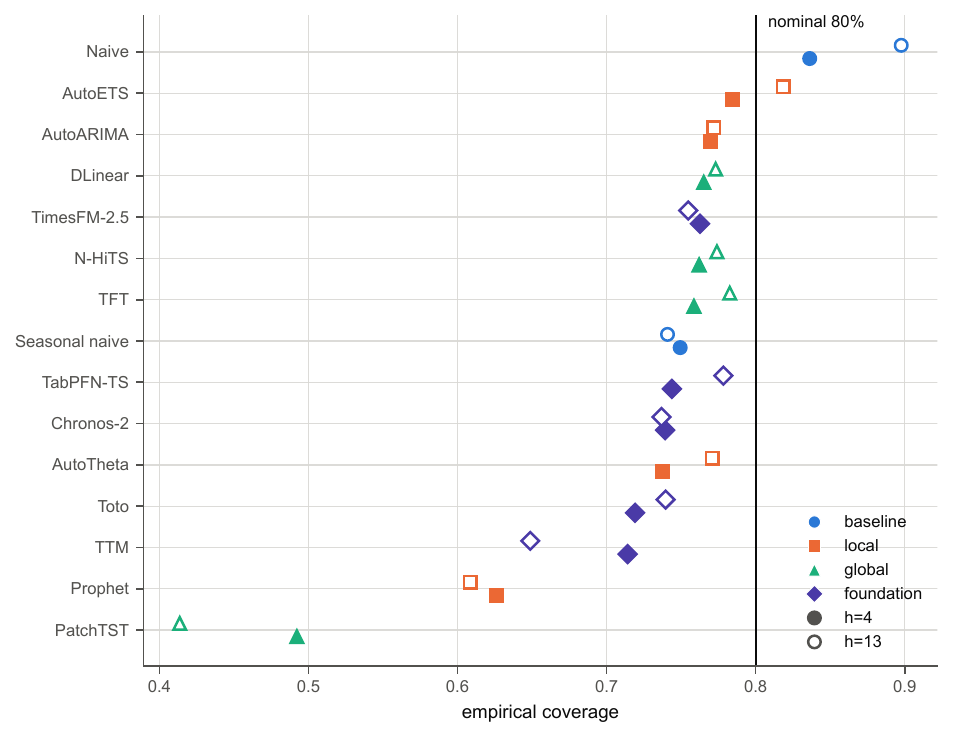}
  \caption{Pooled coverage of the nominal 80\% prediction interval over the
    1{,}000 series of the main comparison: the share of all forecast points
    that fall inside the interval. Filled markers are the four-week horizon
    and open markers the thirteen-week horizon. LightGBM-local and
    LightGBM-global produce point forecasts only and are not shown.}
  \label{fig:coverage}
\end{figure}

Figure~\ref{fig:coverage} shows calibration, the share of all forecast
points that fall inside the nominal 80\% interval. Eleven of the fifteen
models lie between 0.71 and 0.82 at both horizons, all but one of their
values below nominal, and the four accuracy leaders among them (0.74 to 0.77
at four weeks). Three models under-cover clearly: PatchTST (0.49 at four
weeks and 0.41 at thirteen), Prophet (0.63 and 0.61) and TTM at thirteen
weeks (0.65). PatchTST's failure does not come from its loss, since the
other three neural models are trained on the same multi-quantile loss and
reach 0.76 to 0.78. The random walk is the only model that clearly
over-covers, at 0.84 and 0.90. Read together with the CRPS, the figure shows
why coverage alone cannot rank: the random walk has the highest coverage of
any model and one of the two worst CRPS values, because it buys that
coverage with width.

\paragraph{Metric choice} On all 1{,}000 series the rankings under MASE and
sMAPE differ only slightly: at four weeks no model moves more than three
places, and the same four models lead under both. Section~\ref{sec:ranking-flip}
expects the two measures to disagree most on series that contain zeros, and
Table~\ref{tab:ranking-flip} repeats the comparison on the 59 intermittent
series among the 1{,}000. There the difference is much larger: 14 of 17
models change rank, by up to six places, and the leading group changes.
AutoARIMA is twelfth under MASE and sixth under sMAPE, TFT ninth and
fifteenth, and the naive random walk second and first. SMAPE does not score every model on the same points. It
is undefined where both the actual and the forecast are zero, which on these
series removes 35\% of the points for the two naive baselines and 19\% for
TimesFM-2.5, against the 4.3\% that lack an actual for every model. Those
three are therefore ranked under sMAPE on a smaller set of points than the
rest, which is why the rule of Section~\ref{sec:metric-rule} reports the
undefined points beside the measure. The comparison rests on only 59
series, so it shows that the metric decides the ordering on this panel; how
far rankings move in other domains needs panels with more intermittent
series.

\begingroup\small
\begin{table}[htbp]
\centering
\caption{Model ranks under MASE and under sMAPE at the four-week horizon, on all 1{,}000 series of the main comparison and on the 59 intermittent series among them. A positive change means the model ranks worse under sMAPE.}
\label{tab:ranking-flip}
\small
\begin{tabular}{@{}lrrrrrr@{}}
\toprule
 & \multicolumn{3}{c}{all 1{,}000 series} & \multicolumn{3}{c}{59 intermittent series} \\
\cmidrule(lr){2-4}\cmidrule(l){5-7}
 & MASE & sMAPE & & MASE & sMAPE & \\
model & rank & rank & change & rank & rank & change \\
\midrule
Chronos-2 & 1 & 4 & +3 & 4 & 3 & $-$1 \\
TimesFM-2.5 & 2 & 2 & 0 & 5 & 2 & $-$3 \\
AutoARIMA & 3 & 1 & $-$2 & 12 & 6 & $-$6 \\
N-HiTS & 4 & 3 & $-$1 & 7 & 11 & +4 \\
TabPFN-TS & 5 & 6 & +1 & 1 & 4 & +3 \\
AutoTheta & 6 & 5 & $-$1 & 10 & 10 & 0 \\
Toto & 7 & 10 & +3 & 3 & 8 & +5 \\
TFT & 8 & 9 & +1 & 9 & 15 & +6 \\
LightGBM-local & 9 & 8 & $-$1 & 11 & 7 & $-$4 \\
AutoETS & 10 & 7 & $-$3 & 8 & 5 & $-$3 \\
Naive & 11 & 12 & +1 & 2 & 1 & $-$1 \\
DLinear & 12 & 11 & $-$1 & 13 & 12 & $-$1 \\
TTM & 13 & 14 & +1 & 14 & 13 & $-$1 \\
LightGBM-global & 14 & 13 & $-$1 & 15 & 14 & $-$1 \\
Prophet & 15 & 15 & 0 & 16 & 16 & 0 \\
PatchTST & 16 & 16 & 0 & 17 & 17 & 0 \\
Seasonal naive & 17 & 17 & 0 & 6 & 9 & +3 \\
\bottomrule
\end{tabular}
\end{table}

\endgroup

The conclusions of this paper therefore rest on MASE and RMSSE for point
forecasts and on the CRPS for intervals, as the rule of
Section~\ref{sec:metric-rule} sets out; sMAPE is reported only for comparison
with earlier work. MAPE is not used, because it is undefined wherever the
actual is zero and is dominated by near-zero actuals elsewhere: at four
weeks it discards 528 points per model and repeat against 103 for MASE, and
its per-model means (49 to 637) lie far above its medians (10.7 to 16.8).

\subsection{Significance}
\label{sec:significance}

This subsection tests which of the differences in
Table~\ref{tab:main-accuracy} hold, using the three tests of
Section~\ref{sec:testing-protocol} on per-series MASE. The Friedman test
rejects equal mean ranks at both horizons ($\chi^2 = 2357.1$ at four weeks
and $2106.7$ at thirteen, $k = 17$, $N = 1{,}000$, $p < 10^{-300}$), as
Section~\ref{sec:testing-protocol} anticipates for 1{,}000 series; the
results below are therefore about which pairs separate.

\begin{figure}[htbp]
  \centering
  \includegraphics[width=\linewidth]{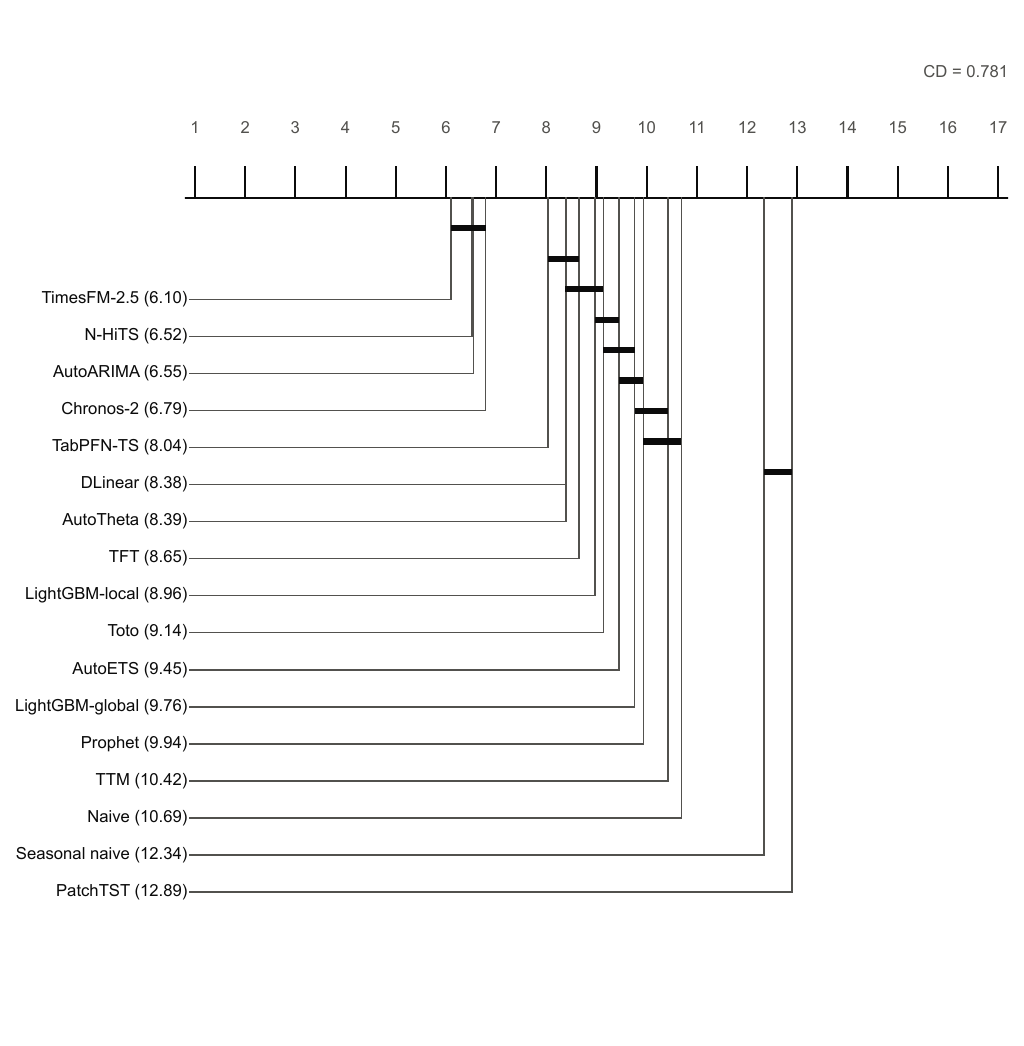}
  \caption{Critical-difference diagram for MASE at the four-week horizon over
    the 1{,}000 series of the main comparison, with each model's mean rank in
    brackets. Models joined by a bar are not distinguishable by the Nemenyi
    test at $\alpha = 0.05$ (critical difference 0.781).}
  \label{fig:cd}
\end{figure}

\paragraph{Four weeks} Figure~\ref{fig:cd} shows the mean ranks and the
groups the Nemenyi test cannot separate. The four leaders of
Table~\ref{tab:main-accuracy} form one group: their mean ranks span 0.69
positions (TimesFM-2.5 6.10, N-HiTS 6.52, AutoARIMA 6.55, Chronos-2 6.79),
inside the critical difference, and the next model, TabPFN-TS, is 1.25
positions behind Chronos-2. The pairwise Diebold--Mariano test agrees. It
separates 104 of the 136 pairs, but none of the six pairs among the four
leaders ($p$ between 0.23 and 0.75, mean loss differentials of at most
0.017 MASE). Each of the four separates from each of the other thirteen
models under all three tests. Mean ranks place TimesFM-2.5 first and
medians place Chronos-2 first; neither ordering is supported by the tests.

\paragraph{Thirteen weeks} The group narrows by one. N-HiTS separates from
TimesFM-2.5 under all three tests ($p = 0.002$ pairwise) and from Chronos-2
under the pairwise test only ($p = 0.038$), but not from AutoARIMA
($p = 0.13$). It also no longer separates from AutoTheta or TabPFN-TS
under the pairwise test ($p = 0.37$ and $0.18$). The three pairs among
TimesFM-2.5, Chronos-2 and AutoARIMA all return pairwise $p$ above 0.5, and
the pairwise test separates 105 of 136 pairs. No model separates from every
other at either horizon.

\paragraph{Agreement between the post-hocs} The two post-hocs disagree on
8 of the 136 pairs at four weeks and on 10 at thirteen
(Table~\ref{tab:posthoc-disagreements}); in 16 of the 18 it is the
Wilcoxon test that separates. One exception lies inside the leading group:
at thirteen weeks only the Nemenyi test separates AutoARIMA from
TimesFM-2.5 (Wilcoxon $p = 0.36$ adjusted, pairwise $p = 0.52$), and since
its verdict depends on the pool, the pair is read as not separated.

\paragraph{Significance and effect size} LightGBM-global separates from
each of the four leaders at four weeks only just ($p$ from 0.041 to
0.048), although its mean loss differential against Chronos-2, 0.442 MASE,
is twenty-five times the largest within the leading group. Its per-series
differential has a standard deviation of 6.57, against 0.19 to 0.27 for
the leaders, so a $p$-value near the threshold here reflects dispersion,
not closeness.

The tests therefore support one accuracy claim: at four weeks, four models
from three families are statistically indistinguishable and ahead of the
other thirteen, and at thirteen weeks three of them remain so. Accuracy
does not choose among them; Section~\ref{sec:cost} compares their cost.

\subsection{Cost}
\label{sec:cost}

This subsection reports the cost of each model, measured as
Section~\ref{sec:cost-instrumentation} describes, and shows that cost is a
property of the model rather than of its family. Table~\ref{tab:cost} gives
the fit, prediction and total time of one run over the 1{,}000 series at
each horizon. For the seven tuned models these are the costs of the
configurations selected in Table~\ref{tab:search-spaces}, the ones that
produced the accuracy in Table~\ref{tab:main-accuracy}.

\begingroup\footnotesize
\begin{table}[htbp]
\centering
\caption{Compute cost of running each model once over 1{,}000 series of the
  main comparison: one fit and one prediction, in seconds on the node of
  Section~\ref{sec:execution}, as the median over origins and repeats. The
  last two columns give the total as a multiple of the cheapest model at
  that horizon, which is in bold.}
\label{tab:cost}
\begin{tabular}{@{}lrrrrrrrr@{}}
\toprule
 & \multicolumn{3}{c}{$h=4$} & \multicolumn{3}{c}{$h=13$} & \multicolumn{2}{c}{$\times$ cheapest} \\
\cmidrule(lr){2-4}\cmidrule(lr){5-7}\cmidrule(l){8-9}
model & fit & predict & total & fit & predict & total & $h=4$ & $h=13$ \\
\midrule
\multicolumn{9}{@{}l}{\emph{Baselines}} \\
Naive & 4.6 & 1.0 & 5.6 & 4.6 & 1.0 & 5.6 & 2.4 & 2.5 \\
Seasonal naive & 4.6 & 1.0 & 5.6 & 4.6 & 1.0 & 5.6 & 2.4 & 2.5 \\
\midrule
\multicolumn{9}{@{}l}{\emph{Local}} \\
AutoARIMA & 3{,}401.6 & 2.1 & 3{,}403.8 & 3{,}401.6 & 2.4 & 3{,}404.0 & 1{,}491 & 1{,}531 \\
AutoETS & 41.9 & 1.3 & 43.2 & 41.9 & 1.5 & 43.4 & 18.9 & 19.5 \\
AutoTheta & 11.8 & 1.3 & 13.0 & 11.8 & 1.5 & 13.3 & 5.7 & 6.0 \\
Prophet & 75.9 & 41.6 & 117.5 & 75.9 & 42.5 & 118.4 & 51.5 & 53.3 \\
LightGBM-local & 280.3 & 37.7 & 318.0 & 280.3 & 112.3 & 392.6 & 139 & 177 \\
\midrule
\multicolumn{9}{@{}l}{\emph{Global}} \\
LightGBM-global & 5.7 & 0.1 & 5.8 & 5.7 & 0.2 & 6.0 & 2.5 & 2.7 \\
TFT & 44.7 & 0.5 & 45.2 & 53.2 & 0.5 & 53.6 & 19.8 & 24.1 \\
PatchTST & 53.8 & 0.6 & 54.4 & 54.1 & 0.6 & 54.8 & 23.9 & 24.6 \\
N-HiTS & 16.4 & 0.5 & 16.8 & 21.4 & 0.5 & 21.9 & 7.4 & 9.8 \\
DLinear & 7.3 & 0.2 & 7.5 & 7.3 & 0.3 & 7.5 & 3.3 & 3.4 \\
\midrule
\multicolumn{9}{@{}l}{\emph{Foundation (zero-shot)}} \\
Chronos-2 & 1.4 & 0.9 & \textbf{2.3} & 1.4 & 0.8 & \textbf{2.2} & 1.0 & 1.0 \\
TimesFM-2.5 & 2.4 & 3.4 & 5.8 & 2.4 & 3.4 & 5.9 & 2.5 & 2.6 \\
Toto & 2.9 & 60.5 & 63.4 & 2.9 & 61.3 & 64.2 & 27.8 & 28.9 \\
TabPFN-TS & 3.3 & 1{,}608.1 & 1{,}611.5 & 3.3 & 1{,}607.1 & 1{,}610.5 & 706 & 725 \\
TTM & 2.1 & 0.3 & 2.4 & 2.1 & 0.3 & 2.4 & 1.1 & 1.1 \\
\bottomrule
\end{tabular}
\end{table}

\endgroup

\paragraph{Range} At four weeks the totals run from 2.3 seconds for
Chronos-2 to 3{,}403.8 for AutoARIMA, a factor of 1{,}491. The cheapest
model is a pretrained transformer and the most expensive a classical
statistical method, the reverse of what the family labels suggest.

\paragraph{Fit and prediction} The two most expensive models spend their
time at opposite ends. AutoARIMA spends 3{,}401.6 seconds fitting and 2.1
predicting, so its cost falls on each retraining. TabPFN-TS spends 3.3
seconds in the fit stage, which for a zero-shot model only loads the
checkpoint, and 1{,}608.1 predicting, so its cost falls on each forecast.
A practitioner who retrains weekly and forecasts once therefore faces a
different cost from one who keeps a model fixed and forecasts often, a
difference that a single total hides.

\paragraph{Family} Cost varies more within the local and foundation
families than between families. Among the local models, AutoTheta costs
13.0 seconds and AutoARIMA 3{,}403.8, a factor of 261; among the foundation
models, Chronos-2 costs 2.3 and TabPFN-TS 1{,}611.5, a factor of 706. The
family medians differ by at most a factor of 21, from 5.6 seconds for the
baselines to 117.5 for the local family. Statements such as ``foundation
models are expensive'' or ``classical methods are cheap'' are therefore not
supported by these measurements, and the cost advantage that
Section~\ref{sec:joint} examines belongs to particular models.

\subsection{The joint picture}
\label{sec:joint}

\begin{figure}[htbp]
  \centering
  \includegraphics[width=\linewidth]{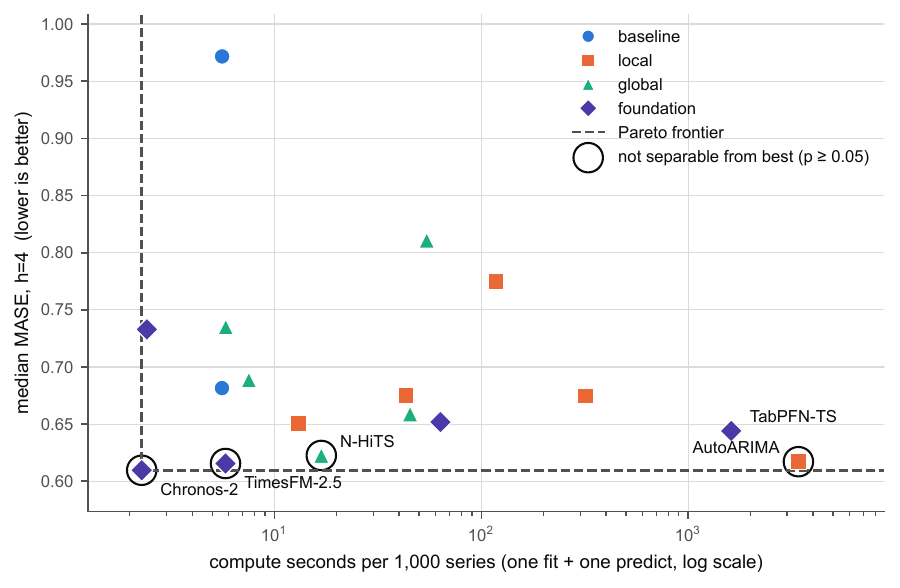}
  \caption{Median MASE against compute-seconds per 1{,}000 series at the
    four-week horizon, with cost on a log scale. The dashed line is the Pareto
    frontier. Ringed models are not separated from Chronos-2, the model with
    the lowest median MASE, by the pairwise Diebold--Mariano test at
    $\alpha = 0.05$.}
  \label{fig:pareto}
\end{figure}

This subsection puts accuracy and cost together and shows that the models
matching AutoARIMA's accuracy cost two to three orders of magnitude less.
Figure~\ref{fig:pareto} plots each model's median MASE from
Table~\ref{tab:main-accuracy} against its total cost from
Table~\ref{tab:cost}. A model is dominated when another model is at least
as good on both axes and better on one; the Pareto frontier is the set of
models that are not dominated.

At four weeks the frontier is a single point: Chronos-2 is both the
cheapest model, at 2.3 seconds, and the one with the lowest median MASE, so
it dominates the other sixteen. At thirteen weeks the frontier has two
points, Chronos-2 at 2.2 seconds and TimesFM-2.5, which has the lowest
median MASE, at 5.9. The frontier orders the leaders by point estimates
that Section~\ref{sec:significance} could not separate; the rings mark the
models whose accuracy the tests treat as equal.

None of the other three leaders separates from AutoARIMA at either horizon
(pairwise $p$ from 0.26 to 0.60 at four weeks and from 0.13 to 0.81 at
thirteen), and all three cost far less. At four weeks AutoARIMA costs
1{,}491 times as much as Chronos-2, 587 times as much as TimesFM-2.5 and
202 times as much as N-HiTS; at thirteen weeks the factors are 1{,}531, 581
and 156. AutoARIMA is among the most accurate models tested and loses only
on cost. N-HiTS has no pretraining and was tuned with the same 20 trials as
the other tuned models, so pretraining does not explain why it matches
AutoARIMA. What the three share is that none of them runs a model search
per series: N-HiTS trains once for the whole panel and the zero-shot models
fit nothing (Section~\ref{sec:paradigms}). On this panel, AutoARIMA's
per-series search adds cost without adding accuracy.

The accuracy results therefore do not favour the foundation models:
Chronos-2 and TimesFM-2.5 do not forecast better than AutoARIMA or N-HiTS
under any of the tests. The four leaders differ in cost: at four weeks
AutoARIMA's accuracy is available for between a two-hundredth and a
fifteen-hundredth of its compute, from both a pretrained and a trained
model.

\subsection{Scaling}
\label{sec:scaling}

This subsection varies the number of series and shows that going from 500
to 4{,}000 series changed the global models' median accuracy by at most
1.5\% while cutting their cost per series by a factor of about seven.
Series count is the axis on which the case for global models rests: a model that fits once across the
panel should get cheaper per series as the panel grows, and theory and
simulation predict that it should also become more
accurate~\citep{local-vs-global-montero-manso,hewamalage-global-simulation}.
The pool allows the test without new data. Of the 7{,}473 series in the
panel, 7{,}125 pass the checks and the 156-week floor of
Section~\ref{sec:preprocessing} (Section~\ref{sec:datasets}), and the
main run's 1{,}000 series are 14\% of them.

Four models run over nested samples of 500, 1{,}000, 2{,}000 and 4{,}000
series, the largest 56\% of the pool. Two trained global models, N-HiTS
and DLinear, are the subjects, since only their forecasts can change
with the panel; Prophet, a local model, and Chronos-2, a zero-shot model,
are controls. AutoARIMA is not rerun: its forecast for a series does not
depend on the rest of the panel and its cost is per series, so the main
run supplies its values. The 1{,}000-series rung is the main sample, the
500-series rung a stratified thinning of it, and each larger rung keeps the
one below and draws the rest per stratum from the unused pool, so the
intermittent share stays between 5.6\% and 5.9\% against the pool's
5.8\%. Hyperparameters are the ones selected at 1{,}000 series, unchanged
at every rung, and every rung ran on the node of
Section~\ref{sec:execution}.

Accuracy is scored on the 500 series that every rung contains. A median
over a different sample moves for reasons unrelated to the model: over each
rung's full sample, Chronos-2's median MASE varies by 2.2\% at four weeks
and 2.1\% at thirteen although it fits nothing
(Appendix~\ref{app:scaling}). On the shared series a local or zero-shot
model's forecast does not depend on the rest of the panel, so any change in
a global model comes from the training series it gained. Chronos-2 gives
the same forecasts at every rung. Prophet's point forecast is the mean of
sampled trajectories, so it varies from run to run by sampling noise alone.

\begin{table}[htbp]
\centering
\caption{Median MASE on the 500 series every rung shares, and compute in
  seconds, against the number of series each model was run over. Fit is the
  four-week fit time; cost is one fit plus one prediction per 1{,}000 series.
  Only N-HiTS and DLinear can change with the number of series. AutoARIMA was not rerun; its row is the main run on the same 500
  series.}
\label{tab:scaling}
\begin{tabular}{@{}lrrrrrr@{}}
\toprule
 & & \multicolumn{2}{c}{median MASE} & & \multicolumn{2}{c}{cost per 1{,}000} \\
\cmidrule(lr){3-4}\cmidrule(l){6-7}
model & series & $h=4$ & $h=13$ & fit & $h=4$ & $h=13$ \\
\midrule
N-HiTS    & 500     & 0.625 & 0.778 & 16.2 & 33.1 & 43.2 \\
          & 1{,}000 & 0.621 & 0.781 & 16.6 & 17.1 & 22.1 \\
          & 2{,}000 & 0.614 & 0.768 & 17.4 & 9.1  & 11.6 \\
          & 4{,}000 & 0.616 & 0.778 & 18.7 & 5.0  & 6.3 \\
\midrule
DLinear   & 500     & 0.654 & 0.794 & 7.5 & 15.4 & 15.4 \\
          & 1{,}000 & 0.667 & 0.808 & 7.6 & 7.9  & 7.9 \\
          & 2{,}000 & 0.674 & 0.811 & 7.9 & 4.1  & 4.1 \\
          & 4{,}000 & 0.662 & 0.800 & 8.4 & 2.2  & 2.2 \\
\midrule
Prophet   & 500     & 0.763 & 0.833 & 36.3  & 114.6 & 115.3 \\
          & 1{,}000 & 0.765 & 0.833 & 72.6  & 115.5 & 116.3 \\
          & 2{,}000 & 0.763 & 0.832 & 145.5 & 116.2 & 116.8 \\
          & 4{,}000 & 0.762 & 0.832 & 291.6 & 116.8 & 117.5 \\
\midrule
Chronos-2 & 500     & 0.608 & 0.752 & 1.3 & 3.6 & 3.4 \\
          & 1{,}000 & 0.608 & 0.752 & 1.4 & 2.3 & 2.2 \\
          & 2{,}000 & 0.608 & 0.752 & 1.6 & 1.6 & 1.6 \\
          & 4{,}000 & 0.608 & 0.752 & 1.9 & 1.3 & 1.4 \\
\midrule
AutoARIMA & 1{,}000 & 0.617 & 0.769 & 3{,}401.6 & 3{,}403.8 & 3{,}404.0 \\
\bottomrule
\end{tabular}
\end{table}

\begin{figure}[htbp]
  \centering
  \includegraphics[width=\linewidth]{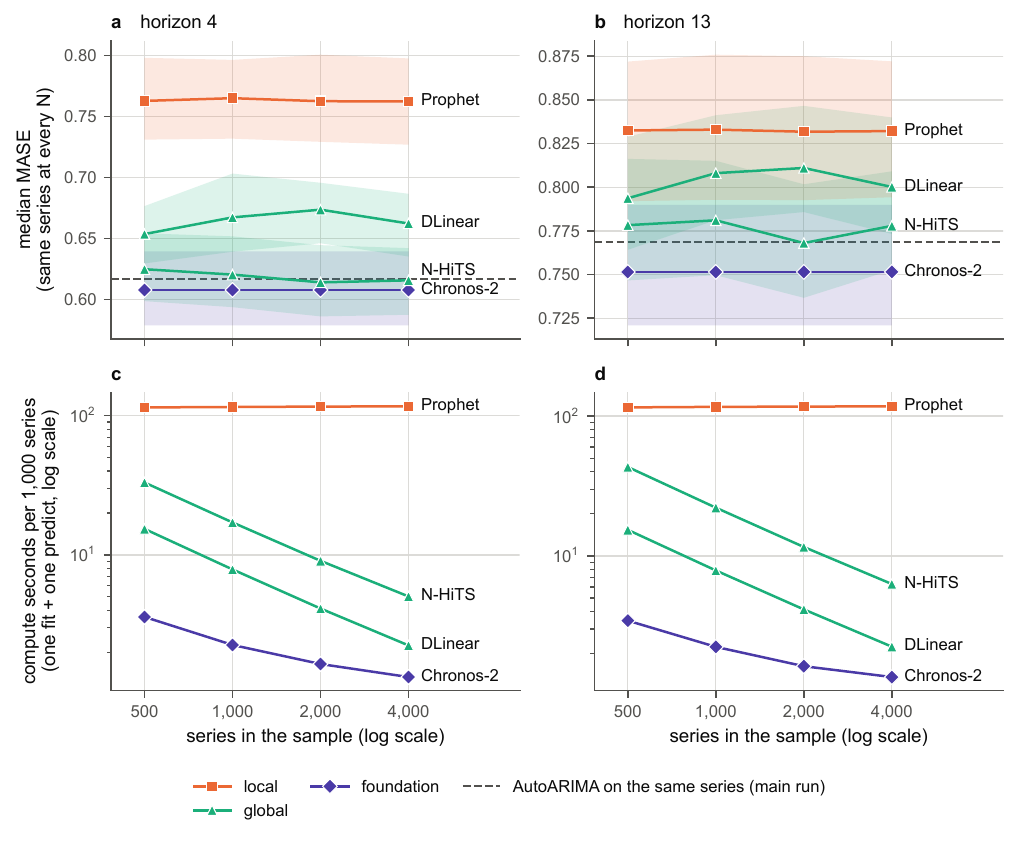}
  \caption{Median MASE on the 500 series every rung shares (a, b) and
    compute-seconds per 1{,}000 series (c, d) against the number of series
    the models were run over, with series count and cost on log scales.
    Shaded bands are 95\% bootstrap
    intervals over series. The dashed line is AutoARIMA on the same 500
    series, from the main run.}
  \label{fig:scaling}
\end{figure}

Table~\ref{tab:scaling} gives the medians and costs at each size, and
Table~\ref{tab:paired-tests} in the appendix tests the changes per series
with a Wilcoxon signed-rank test. The test does not cluster by subcategory
as Section~\ref{sec:testing-protocol} does, so it separates more readily;
the effects below are small either way. N-HiTS improved from 0.625 to 0.616
median MASE at four weeks (1.5\%), a median per-series gain of 0.006, on
56\% of series ($p = 0.003$), and did not change at thirteen weeks (0.778
at both ends, $p = 0.86$). DLinear got worse, by a median per-series 0.003
at four weeks ($p = 0.04$) and 0.012 at thirteen ($p < 10^{-9}$, worse on
64\% of series): one linear map shared by all series has more heterogeneity to absorb as the
panel grows, and absorbs it by fitting each series less well. The controls
behaved as designed: Chronos-2's medians are identical at every rung, and
Prophet's differ by at most 0.003, with no change from 500 to 4{,}000
series ($p = 0.71$ and $0.24$).

The ordering against AutoARIMA from Section~\ref{sec:significance} holds at
every rung. N-HiTS does not separate from AutoARIMA at any size ($p$ from
0.15 to 0.94 at four weeks and from 0.19 to 0.82 at thirteen), and DLinear
and Prophet are worse at every rung and both horizons ($p < 10^{-3}$). At
four weeks N-HiTS's median is 0.4\% below AutoARIMA's at 2{,}000 series and
0.1\% below at 4{,}000; at thirteen weeks it is 0.1\% below at 2{,}000 and 1.2\% above at 4{,}000. All of these lie inside the paired test's uncertainty. The result is parity at every
size up to more than half the pool, not superiority. For comparison,
tuning changed N-HiTS by 12\% (Section~\ref{sec:tuning}) and sample
composition changes Chronos-2 by 2\%; the effect of series count, at most
1.5\% from 500 to 4{,}000 series, is the smallest of the three.

Figure~\ref{fig:scaling}c--d shows that cost separates the families as
amortisation predicts. Prophet fits each series separately, so its cost per
1{,}000 series is flat, 114.6 seconds at 500 series and 116.8 at 4{,}000,
as by construction is that of AutoARIMA and every other model whose cost is
per series. N-HiTS trains for a fixed number of steps whatever the panel size, so its
four-week fit grows only from 16.2 to 18.7 seconds and its cost per
1{,}000 series falls from 33.1 seconds to 5.0, a factor of 6.6 for eight
times the series (6.9 at thirteen weeks, from 43.2 to 6.3). DLinear falls
from 15.4 to 2.2. Chronos-2 loads a checkpoint instead of training, so it
falls less, from 3.6 to 1.3, towards its inference cost of 0.85 seconds
per 1{,}000 series.

The cost ratio of Section~\ref{sec:joint} therefore grows with the panel.
AutoARIMA costs 103 times as much as N-HiTS at 500 series, 199 times at
1{,}000 (202 in the main run) and 677 times at 4{,}000, because its
3{,}403.8 seconds per 1{,}000 series does not fall. Up to 4{,}000 series a
fixed training run kept N-HiTS level with AutoARIMA in accuracy, so the
larger ratio costs nothing in accuracy. The limits of the ladder are listed
with the other limitations in Section~\ref{sec:discussion}.

\subsection{Crossover analysis}
\label{sec:crossover}

This subsection states which of the three crossovers of
Section~\ref{sec:question} the evidence settles: the ladder finds no
cardinality crossover between 500 and 4{,}000 series, the history-length
crossover was not tested, and the data-character crossover needs another
panel.

Neither global model on the ladder separates from AutoARIMA in its favour
between 500 and 4{,}000 series (Section~\ref{sec:scaling}). N-HiTS's
median falls below AutoARIMA's at 2{,}000 series, by 0.4\% at four weeks
and 0.1\% at thirteen, and at 4{,}000 by 0.1\% at four weeks, but the
paired test does not separate them at any size or horizon. DLinear stays
significantly behind at every size, 7.4\% above AutoARIMA's median at four
weeks and 4.1\% at thirteen at 4{,}000 series. The series are long: a
median of 232 weekly observations (minimum 156), of which 202 precede the
first forecast origin, about four annual cycles. With that much history
AutoARIMA reaches the leading group from each series' own data, and eight
times more series moved N-HiTS's median by at most 1.7\% across the rungs.
Whether a crossover occurs above 4{,}000 series, where the pool has at
most 3{,}125 more, the ladder does not show.

The second crossover, the history length below which zero-shot models
overtake trained ones, lies on a different axis: history per series rather
than number of series. Every rung keeps each series' full history, so every
result in this paper describes long series, and the parity of the four
leaders says nothing about short ones. This crossover can be tested on the
same panel by cutting the history before each origin, as
Section~\ref{sec:discussion} sets out.

The third crossover, a reordering with data character, needs a contrasting
domain. On this panel the random walk beats the seasonal naive by a wide
margin (0.682 against 0.972 median MASE at four weeks,
Section~\ref{sec:accuracy}): last week's value predicts better than the
same week a year earlier. No panel with a strong, stable annual
cycle was available to this study, so every claim in this paper is limited
to weekly produce demand at market level.
\section{A Cost-Aware Selection Rule}
\label{sec:framework}

Section~\ref{sec:question} asked which estimation regime a practitioner
should choose given a panel's characteristic vector and a compute budget,
and under which measure the choice should be judged. This section answers
with an explicit rule set that compresses Sections~\ref{sec:accuracy}
to~\ref{sec:crossover} into a form a practitioner can apply. Each rule is
tied to the table or test it rests on and is stated with the range of the
vector over which it was observed.

\subsection{What the results support}

Three findings carry the rules, and each is summarised below.

\paragraph{Accuracy did not separate the leading group.} On long, dense
series four models from three families are statistically indistinguishable
at four weeks: Chronos-2, TimesFM-2.5, AutoARIMA and N-HiTS, separated by
0.013 median MASE end to end and by pairwise $p$-values between 0.23 and
0.75 (Section~\ref{sec:significance}). At thirteen weeks N-HiTS separates
from TimesFM-2.5 under every test and from Chronos-2 under the pairwise
test only, and the other three remain tied. Their compute, by contrast,
spans three orders of magnitude (Table~\ref{tab:cost}), and
Figure~\ref{fig:pareto} shows the Pareto frontier collapsing to one point
at four weeks and two at thirteen. Within the leading group the choice is
therefore a cost decision, and the cost is structured: AutoARIMA pays
almost all of its cost in fitting, once per retraining cycle, whereas a
zero-shot model pays at inference, every time it forecasts
(Section~\ref{sec:cost}). A practitioner who retrains weekly and forecasts
once, and one who holds a model and forecasts continuously, read
Table~\ref{tab:cost} differently, and the rule below keeps the two cases
apart.

\paragraph{Panel size did not change the ordering.} Between 500 and
4{,}000 series, scored on the same 500 series at every size, the ordering
of Section~\ref{sec:significance} held at every rung
(Table~\ref{tab:scaling}). Eight times more series improved N-HiTS by a
median of about 1\% per series at four weeks and not at all at thirteen,
moved DLinear the wrong way, and left N-HiTS indistinguishable from
AutoARIMA at all four sizes. What the panel's size changed was cost: the
trained global model's compute per 1{,}000 series fell from 33.1 seconds
to 5.0 while every per-series method's stayed flat, so N-HiTS's cost
advantage over AutoARIMA grew from 103 times at 500 series to 677 at
4{,}000. On this panel cardinality is a cost axis, not an accuracy axis.

\paragraph{On intermittent series the measure decided the ranking.} On the
59 intermittent series, 14 of 17 models changed rank between sMAPE and
MASE (Table~\ref{tab:ranking-flip}), and the dense-series leading group did
not survive the change of stratum either. Under MASE the four models within
about 0.008 of the top are TabPFN-TS, the naive random walk, Toto and
Chronos-2; AutoARIMA falls to twelfth and N-HiTS to seventh. Only
TabPFN-TS has a lower median than the random walk, and none of the gaps at
the top is tested on 59 series. On all 1{,}000 series the random walk
already beats six of the sixteen other models at four weeks
(Section~\ref{sec:accuracy}). The measure, and the naive baseline scored
under it, have to be fixed before any model is compared, and
Section~\ref{sec:metric-rule} says how.

\subsection{The rule set}

Table~\ref{tab:rules} states the rules. The input is the characteristic
vector of Section~\ref{sec:characteristics}, that is cardinality $N$,
seasonal ratio $T/m$, intermittency and horizon $h$, together with the
budget $B$ in compute-seconds per 1{,}000 series. The output is a measure
and a model, or a short list of models ordered by cost. The rightmost
column is the range over which each rule was observed and is part of the
rule: a practitioner outside it is extrapolating.

\begin{table}[htbp]
\centering
\caption{The selection rule. $B$ is the compute budget in seconds per
  1{,}000 series on the node of Section~\ref{sec:execution}; on other
 hardware the seconds change and the ratios between models transfer better.}
\label{tab:rules}
\footnotesize
\setlength{\tabcolsep}{3pt}\setlength{\tblw}{\dimexpr\linewidth-24pt\relax}
\begin{tabular}{@{}>{\raggedright\arraybackslash}p{0.035\tblw}>{\raggedright\arraybackslash}p{0.200\tblw}>{\raggedright\arraybackslash}p{0.435\tblw}>{\raggedright\arraybackslash}p{0.155\tblw}>{\raggedright\arraybackslash}p{0.175\tblw}@{}}
\toprule
& If & Then & Rests on & Observed over \\
\midrule
1 & Any panel & Fix the measure before the model: MASE and RMSSE with a
  shared per-series denominator, sMAPE only for continuity, MAPE never.
  Score the naive and seasonal naive under it and drop any candidate that
  fails to beat the better of the two. &
  Sec.~\ref{sec:metric-rule}; Table~\ref{tab:ranking-flip};
  Sec.~\ref{sec:accuracy} & 1{,}000 series, $h = 4, 13$ \\[3pt]
2 & Long, dense series: $T/m \approx 4.5$, zero share below 0.05,
  $h = 4$ or $13$ & Accuracy does not choose. Chronos-2, TimesFM-2.5,
  AutoARIMA and N-HiTS are indistinguishable at four weeks; choose among
  them by $B$ (rule 3). At thirteen weeks the group narrows to three:
  N-HiTS separates from TimesFM-2.5. &
  Table~\ref{tab:main-accuracy}; Sec.~\ref{sec:significance};
  Fig.~\ref{fig:pareto} & $N = 1{,}000$ pooled sample, 94\% of it dense;
  median $T = 232$, $m = 52$ \\[3pt]
3 & $B$ below about 10 s per 1{,}000 series & Within the leading group,
  zero-shot: Chronos-2 (2.3 s) or TimesFM-2.5 (5.8 s; best median at
  thirteen weeks). Cost is paid at every forecast, not at retraining. &
  Table~\ref{tab:cost}; Fig.~\ref{fig:pareto} & as rule 2 \\
  & $B$ below about 25 s and a model fitted to the panel required &
  N-HiTS (16.8 s at four weeks, 21.9 at thirteen); tune it under the same
  budget as the alternatives, since tuning moved it by 12\%. &
  Table~\ref{tab:cost}; Sec.~\ref{sec:tuning} & as rule 2 \\
  & $B$ unconstrained and a per-series model required & AutoARIMA
  (3{,}403.8 s), of which 2.1 s is prediction: pay once per retraining
  cycle, then forecast for nearly nothing. & Table~\ref{tab:cost};
  Sec.~\ref{sec:cost} & as rule 2 \\[3pt]
4 & $N$ between 500 and 4{,}000 at the same $T$ & The ordering of rule 2
  does not change. N-HiTS is indistinguishable from AutoARIMA at every
  rung ($p \ge 0.15$), and its median is within 0.4\% of AutoARIMA's at
  four weeks from 2{,}000 series; its cost per 1{,}000 series falls
  6.6-fold over the range while per-series methods stay flat, so its
  advantage over AutoARIMA grows from 103 times at 500 series to 677 at
  4{,}000. &
  Table~\ref{tab:scaling}; Table~\ref{tab:paired-tests};
  Fig.~\ref{fig:scaling} & $N = 500$ to $4{,}000$, median $T = 232$ \\[3pt]
5 & Intermittent series: zero share of 0.05 or more & Rule 2 does not
  transfer. Under MASE the top four are TabPFN-TS, naive, Toto and
  Chronos-2, within about 0.008 of each other and untested on 59 series;
  AutoARIMA ranks twelfth and N-HiTS seventh. Use the random walk as the
  default and adopt a model only where a paired test shows it beats the
  random walk; a percentage error would reorder the list. &
  Table~\ref{tab:ranking-flip} & 59 series, $h = 4$ \\[3pt]
6 & A probabilistic requirement & Rank by the CRPS and read coverage
  beside it. Chronos-2, TimesFM-2.5 and N-HiTS are first to third on the
  CRPS at both horizons. PatchTST (0.49, 0.41) and Prophet (0.63, 0.61)
  under-cover; the random walk over-covers (0.84, 0.90) and pays for it in
  width. &
  Fig.~\ref{fig:coverage}; Table~\ref{tab:full-metrics} & 1{,}000 series,
  $h = 4, 13$ \\
\bottomrule
\end{tabular}
\end{table}

Two remarks on reading the table. First, rule 3's thresholds belong to the
node, not to the methods: the seconds in Table~\ref{tab:cost} were measured
on one node under the conventions of
Section~\ref{sec:cost-instrumentation}, and on other hardware they will
differ. The ratios between models are the more transferable quantity.
AutoARIMA's gap to the other three leaders, 202 to 1{,}491 times, is far
larger than the session-to-session shift that section reports; the
thresholds between Chronos-2, TimesFM-2.5 and N-HiTS, which lie within a
factor of seven of each other, are the ones a change of node could move.
Second, the rules are deliberately not a meta-learner. The feature-based
methods of
Section~\ref{sec:related-evaluation}~\citep{fforma,fforms-meta-learning}
select or weight local methods per series on accuracy alone; a rule that
spans three estimation regimes and turns on a budget should be simple
enough to apply by hand.
\section{Discussion}
\label{sec:discussion}

\subsection{The findings against prior evidence}

Four strands of prior evidence help place the findings. The TFT paper
reports 7\% lower P50 loss than the next-best model across four datasets,
with the ARIMA figures carried over from earlier work and training time
given for TFT alone~\citep{tft}. Here the standing reverses: AutoARIMA is
in the leading group and TFT is not (0.617 against 0.659 median MASE at
four weeks), although TFT costs 45.2 compute-seconds per 1{,}000 series and
AutoARIMA 3{,}403.8. The settings differ, but the comparison shows that a
cost column changes how such a ranking reads.

M5 found that at product and product-store level ``simple to implement and
computationally cheap methods such as exponential smoothing were still
competitive''~\citep{m5-accuracy-2022}, and the results agree: at this low
level of aggregation the random walk beats six of the sixteen other models
and AutoARIMA ties the leaders. Cross-learning, which won M5 with prices,
promotions and calendar as inputs, takes a different form here: without
covariates the same LightGBM scoped locally beats itself scoped globally,
while the global N-HiTS reaches the leading group, so the gain comes
through the architecture rather than the scope.

fev-bench concludes that ``all pretrained models are substantially more
accurate and faster than the best statistical and task-specific
models''~\citep{fev-bench}. On one node for every model, the speed half
holds: Chronos-2 needs 1/1{,}491 of AutoARIMA's compute. On accuracy the
clustered paired test does not separate it from AutoARIMA, TimesFM-2.5 or
N-HiTS, so on this panel the pretrained models match the leaders in
accuracy and surpass them in cost.

Finally, two cautionary results recur. Brigato et al.\ find that most
architectures fail to beat DLinear once efficiency is
weighed~\citep{no-champions-brigato}; here DLinear is cheap but trails the
random walk at four weeks, so the efficient reference point is a
pretrained model. And as Hewamalage et al.\ found for Autoformer on
exchange rates~\citep{eval-pitfalls-hewamalage}, the random walk beats five
forecasting methods here, which a benchmark without it would not show.

\subsection{What the cost axis changes}

Foundation models are often assumed to be expensive to run.
Table~\ref{tab:cost} does not bear this out: the two cheapest models are
pretrained (Chronos-2 at 2.3 seconds per 1{,}000 series, TTM at 2.4), the
spread inside the pretrained family (706-fold) exceeds the gap between
family medians, and the most expensive model is the classical AutoARIMA.
Cost is a property of an architecture, not of a family label.

Two further points follow. The cost that matters is the one the deployment
cadence charges: AutoARIMA spends almost all of its time fitting and
TabPFN-TS almost all of its time predicting, so retraining quarterly and
retraining weekly favour different models. The figures here measure
throughput, the time to forecast a whole panel, which Januschowski et al.\
distinguish from the latency of forecasting one item~\citep{januschowski-criteria}.
And cardinality moves the comparison in one direction: per-series methods
cost the same per series at any size while amortised methods cost less, so
AutoARIMA's ratio to N-HiTS grew from 103 at 500 series to 677 at 4{,}000.
On this panel the choice among four equally accurate methods is a choice of
cost structure: a per-series search at every retraining, a training run
whose cost per series falls as the panel grows, or a pretrained model that
pays at inference.

\subsection{Future work}

The released harness and protocol extend directly to three questions this
study opens.

The first is a second axis for the ladder. Section~\ref{sec:scaling} varied
the number of series with each series' history fixed; the same design can
vary history instead, with the same four models and 500-series evaluation
set and the training window cut to roughly one and a half, two and three
years before every origin. This is the axis on which zero-shot models are
expected to overtake trained ones (Section~\ref{sec:crossover}), and the
panel supports it without new data. The pool also holds 3{,}125 series
beyond the largest rung, enough to extend the number-of-series axis past
4{,}000.

The second is a panel with a strong, stable annual cycle, of the kind
energy load or traffic supplies, run under the identical protocol. It would
locate the third crossover of Section~\ref{sec:question}, the reordering of
methods with data character, and would allow the selection rule of
Section~\ref{sec:framework} to be compared with an always-global and an
oracle policy across domains.

The third is a fine-tuning arm and a covariate arm. Fine-tuning Chronos-2
and TTM on the panel, with the compute of doing so measured on the same
node, would show whether the leading group can be separated and at what
cost; supplying prices and promotions would show whether the cross-learning
result of M5 returns once the inputs it relied on are present. Both would
be read on the same two axes as this study, accuracy and cost.

\section{Conclusion}
\label{sec:conclusion}

This paper asked a practitioner's question of a production panel: which
forecasting method to choose, at what cost, and judged by which measure.
Seventeen models, five from each of the local, global and foundation
families and two baselines, were evaluated on a stratified sample of
1{,}000 of 7{,}473 weekly series of produce demand at market level, and
four of them were rerun on nested samples of 500 to 4{,}000 series. The
panel is licensed and unpublished, so no public pretraining corpus contains
it. Every model ran under one protocol, one tuning budget and one compute
node, with accuracy and compute reported together and every comparison
tested series by series.

Three findings emerge. First, we evaluated the accuracy of every model at
four and thirteen weeks, and the most accurate models of the three families
finish level: Chronos-2 and TimesFM-2.5 among the foundation models,
AutoARIMA among the local models and N-HiTS among the global models are
statistically indistinguishable at four weeks. Their compute, however,
spans three orders of magnitude: Chronos-2, a pretrained Transformer, is
the cheapest model in the roster, and AutoARIMA, a classical method, is the
most expensive at 1{,}491 times its cost. Second, panel size
changes cost, not ordering. From 500 to 4{,}000 series, N-HiTS gained about
1\% in median per-series accuracy and remained level with AutoARIMA at
every size, while its compute per series fell 6.6-fold and its cost
advantage over AutoARIMA widened from 103-fold to 677-fold. On long series,
the number of series is a cost axis rather than an accuracy axis. Third, on
intermittent series the error measure decides the ranking: 14 of 17 models
change rank between sMAPE and MASE, and the leading group of the dense
series does not carry over. The measure, and the naive baseline scored
under it, must therefore be fixed before any model is compared.

These findings yield a selection rule, stated with the range over which it
was observed. On long, dense panels, choose within the leading group by the
cost of producing the forecast and by how often the model is retrained; on
intermittent series, fix the measure and the naive baseline first. More
broadly, the results argue that forecasting benchmarks should report
compute beside accuracy and test differences series by series: on this
panel, family labels misstate cost, and median rankings suggest
differences that the tests do not confirm.

\backmatter

\section*{Statements and Declarations}

\bmhead{Funding} No funding was received for conducting this study.

\bmhead{Competing interests} The authors declare no competing interests.

\bmhead{Ethics approval and consent} Not applicable. The study uses
aggregated commercial sales data and involves no human participants.

\bmhead{Data availability} The SPINS panel is licensed and cannot be
redistributed. The scope filters, sampling configuration and seeds that
define the extract, the frozen sample identifiers, and the complete
per-series metric and timing tables produced by the benchmark are released
with the code, so that a holder of the same subscription can reconstruct
the panel and any reader can re-analyse the results.

\bmhead{Code availability} The benchmark harness, model adapters,
configurations, node definition and report scripts are released under the
MIT licence. The repository is
\url{https://github.com/kohyar/forecasting-benchmark}.

\newcounter{mainfigure}\setcounter{mainfigure}{\value{figure}}
\newcounter{maintable}\setcounter{maintable}{\value{table}}
\begin{appendices}
\setcounter{figure}{\value{mainfigure}}
\setcounter{table}{\value{maintable}}
\renewcommand{\thefigure}{\arabic{figure}}
\renewcommand{\thetable}{\arabic{table}}
\section{Hyperparameter search spaces}
\label{app:search-spaces}

Table~\ref{tab:search-spaces} lists every hyperparameter the external
search could move, its declared range and the value the 20-trial search
selected. The objective was mean MASE on a validation split taken before
the first forecast origin, the sampler was Optuna's default with a fixed
seed of 42, and the selected configuration was then applied unchanged at
every origin, repeat and ladder rung. Four selections sit at or next to the edge of their range and are the ones
Section~\ref{sec:tuning} names: N-HiTS at the \texttt{max\_steps} ceiling
of 800, PatchTST within 7\% of the learning-rate floor of $10^{-4}$,
LightGBM-global within 1\% of the learning-rate ceiling of 0.2, and
LightGBM-local within 2\% of the learning-rate floor of 0.01. Two more sit
close to an edge: DLinear's learning rate, 0.0087 against a ceiling of
0.01, and TFT's hidden size of 128, the top of its grid. Prophet's search
kept the library's default changepoint prior and additive seasonality but
chose a much smaller seasonality prior, 0.16 against the default of 10.

\begingroup\footnotesize
\begin{table}[htbp]
\centering
\caption{Declared search range of every hyperparameter the external
  search could move, and the value the 20-trial search selected. Ranges
  marked log were sampled on a logarithmic scale.}
\label{tab:search-spaces}
\begin{tabular}{@{}lllr@{}}
\toprule
model & hyperparameter & range & selected \\
\midrule
Prophet & \texttt{changepoint\_prior\_scale} & $10^{-3}$--0.5, log & 0.0533 \\
 & \texttt{seasonality\_prior\_scale} & $10^{-2}$--10, log & 0.155 \\
 & \texttt{seasonality\_mode} & \{additive, multiplicative\} & additive \\
\midrule
LightGBM-local & \texttt{n\_estimators} & 100--600 & 500 \\
 & \texttt{learning\_rate} & $10^{-2}$--0.2, log & 0.0101 \\
 & \texttt{num\_leaves} & 15--127, log & 70 \\
 & \texttt{min\_child\_samples} & 5--60 & 13 \\
\midrule
LightGBM-global & \texttt{n\_estimators} & 100--600 & 500 \\
 & \texttt{learning\_rate} & $10^{-2}$--0.2, log & 0.199 \\
 & \texttt{num\_leaves} & 15--127, log & 91 \\
 & \texttt{min\_child\_samples} & 5--60 & 48 \\
\midrule
TFT & \texttt{learning\_rate} & $10^{-4}$--$10^{-2}$, log & 0.00104 \\
 & \texttt{max\_steps} & 100--800 & 400 \\
 & \texttt{batch\_size} & \{16, 32, 64\} & 32 \\
 & \texttt{scaler\_type} & \{standard, robust\} & standard \\
 & \texttt{hidden\_size} & \{32, 64, 128\} & 128 \\
\midrule
PatchTST & \texttt{learning\_rate} & $10^{-4}$--$10^{-2}$, log & 0.000106 \\
 & \texttt{max\_steps} & 100--800 & 700 \\
 & \texttt{batch\_size} & \{16, 32, 64\} & 16 \\
 & \texttt{scaler\_type} & \{standard, robust\} & robust \\
\midrule
N-HiTS & \texttt{learning\_rate} & $10^{-4}$--$10^{-2}$, log & 0.000561 \\
 & \texttt{max\_steps} & 100--800 & 800 \\
 & \texttt{batch\_size} & \{16, 32, 64\} & 16 \\
 & \texttt{scaler\_type} & \{standard, robust\} & standard \\
\midrule
DLinear & \texttt{learning\_rate} & $10^{-4}$--$10^{-2}$, log & 0.0087 \\
 & \texttt{max\_steps} & 100--800 & 600 \\
 & \texttt{batch\_size} & \{16, 32, 64\} & 64 \\
 & \texttt{scaler\_type} & \{standard, robust\} & standard \\
\bottomrule
\end{tabular}
\end{table}

\endgroup

\section{Complete result tables}
\label{app:tables}

Table~\ref{tab:full-metrics} extends Table~\ref{tab:main-accuracy} with the
probabilistic measures: the CRPS computed as twice the mean pinball loss
over the nine quantiles of Section~\ref{sec:metric-families}, the mean
pinball loss itself, and the empirical coverage of the nominal 80\%
interval. The point and probabilistic scores are medians over series, folds
and repeats under the same aggregation as the main table; coverage is
pooled over all forecast points, as in Figure~\ref{fig:coverage}, since a
median over four or thirteen points per series can only take a few values.
The two LightGBM configurations produced point forecasts only and have no
probabilistic entries. At four weeks, 309 scored points, summed over the
five folds and three repeats, lack an actual and are undefined under every
metric; sMAPE additionally
loses points where actual and forecast are both zero, which takes its total
to 378 for AutoARIMA, 828 for TimesFM-2.5 and about 1{,}400 for the two naive
baselines, whose forecasts repeat an observed zero. The counts are released
beside the metric for every model.

\begin{widetables}
\begin{table}[htbp]
\centering
\caption{Median point and probabilistic accuracy by model and horizon over
  the 1{,}000 series of the main comparison. The CRPS is twice the mean
  pinball loss over the nine quantiles, and both are in the units of the
  series. Coverage is the share of all forecast points inside the nominal
  80\% interval. The lowest value in each column except coverage is in
  bold; sMAPE is in percent.}
\label{tab:full-metrics}
\begin{tabular}{@{}lrrrrrrrrrrrr@{}}
\toprule
 & \multicolumn{2}{c}{MASE} & \multicolumn{2}{c}{RMSSE} & \multicolumn{2}{c}{sMAPE} & \multicolumn{2}{c}{CRPS} & \multicolumn{2}{c}{pinball} & \multicolumn{2}{c}{coverage} \\
\cmidrule(lr){2-3}\cmidrule(lr){4-5}\cmidrule(lr){6-7}\cmidrule(lr){8-9}\cmidrule(lr){10-11}\cmidrule(l){12-13}
model & $h=4$ & $h=13$ & $h=4$ & $h=13$ & $h=4$ & $h=13$ & $h=4$ & $h=13$ & $h=4$ & $h=13$ & $h=4$ & $h=13$ \\
\midrule
\multicolumn{13}{@{}l}{\emph{Baselines}} \\
Naive & 0.682 & 0.912 & 0.614 & 0.855 & 12.31 & 15.26 & 3{,}153 & 4{,}608 & 1{,}577 & 2{,}304 & 0.84 & 0.90 \\
Seasonal naive & 0.972 & 1.036 & 0.841 & 0.965 & 17.11 & 17.70 & 4{,}197 & 4{,}519 & 2{,}098 & 2{,}259 & 0.75 & 0.74 \\
\midrule
\multicolumn{13}{@{}l}{\emph{Local}} \\
AutoARIMA & 0.617 & 0.770 & \textbf{0.552} & 0.728 & \textbf{11.09} & 12.99 & 2{,}608 & 3{,}431 & 1{,}304 & 1{,}716 & 0.77 & 0.77 \\
AutoETS & 0.675 & 0.872 & 0.601 & 0.819 & 11.94 & 14.17 & 2{,}921 & 4{,}000 & 1{,}460 & 2{,}000 & 0.78 & 0.82 \\
AutoTheta & 0.651 & 0.799 & 0.580 & 0.752 & 11.63 & 13.38 & 2{,}891 & 3{,}743 & 1{,}445 & 1{,}872 & 0.74 & 0.77 \\
Prophet & 0.775 & 0.845 & 0.663 & 0.771 & 13.44 & 14.05 & 3{,}092 & 3{,}526 & 1{,}546 & 1{,}763 & 0.63 & 0.61 \\
LightGBM-local & 0.675 & 0.840 & 0.603 & 0.784 & 11.98 & 13.75 &  &  &  &  &  &  \\
\midrule
\multicolumn{13}{@{}l}{\emph{Global}} \\
LightGBM-global & 0.735 & 0.933 & 0.648 & 0.856 & 12.69 & 15.38 &  &  &  &  &  &  \\
TFT & 0.659 & 0.818 & 0.594 & 0.766 & 12.01 & 13.56 & 2{,}669 & 3{,}391 & 1{,}335 & 1{,}695 & 0.76 & 0.78 \\
PatchTST & 0.811 & 0.947 & 0.704 & 0.875 & 14.34 & 16.30 & 3{,}031 & 3{,}895 & 1{,}515 & 1{,}947 & 0.49 & 0.41 \\
N-HiTS & 0.623 & 0.783 & 0.553 & 0.740 & 11.31 & 12.97 & 2{,}503 & 3{,}222 & 1{,}251 & 1{,}611 & 0.76 & 0.77 \\
DLinear & 0.689 & 0.835 & 0.613 & 0.784 & 12.19 & 13.80 & 2{,}969 & 3{,}626 & 1{,}484 & 1{,}813 & 0.77 & 0.77 \\
\midrule
\multicolumn{13}{@{}l}{\emph{Foundation (zero-shot)}} \\
Chronos-2 & \textbf{0.610} & 0.767 & \textbf{0.552} & 0.735 & 11.36 & 13.18 & \textbf{2{,}443} & 3{,}118 & \textbf{1{,}221} & 1{,}559 & 0.74 & 0.74 \\
TimesFM-2.5 & 0.616 & \textbf{0.748} & 0.557 & \textbf{0.717} & 11.24 & \textbf{12.51} & 2{,}471 & \textbf{3{,}062} & 1{,}236 & \textbf{1{,}531} & 0.76 & 0.75 \\
Toto & 0.652 & 0.845 & 0.591 & 0.809 & 12.10 & 14.33 & 2{,}661 & 3{,}553 & 1{,}330 & 1{,}777 & 0.72 & 0.74 \\
TabPFN-TS & 0.644 & 0.798 & 0.578 & 0.755 & 11.63 & 13.68 & 2{,}570 & 3{,}322 & 1{,}285 & 1{,}661 & 0.74 & 0.78 \\
TTM & 0.733 & 0.890 & 0.643 & 0.819 & 13.07 & 14.55 & 3{,}041 & 3{,}812 & 1{,}521 & 1{,}906 & 0.71 & 0.65 \\
\bottomrule
\end{tabular}
\end{table}

\end{widetables}

Table~\ref{tab:posthoc-disagreements} lists the pairs on which the two
post-hocs of Section~\ref{sec:testing-protocol} disagree, with the
clustered pairwise $p$ for each. The remaining analysis tables are released
as data rather than typeset: the two 136-pair tables of clustered pairwise
$p$-values and mean loss differentials, the full post-hoc tables at each
horizon, and the bootstrap intervals on per-series skill against the
seasonal naive. Each is written by the released \texttt{run\_stats.py} from
the metric file and is reproducible from it.

\begin{table}[htbp]
\centering
\caption{Pairs on which the Nemenyi and the Holm-adjusted Wilcoxon post-hocs
  disagree, over the 1{,}000 series of the main comparison. The model with the
  lower mean rank is listed first. A pair is separated by the Nemenyi test when
  its mean-rank difference exceeds the critical difference of 0.781, and by
  the Wilcoxon test when its adjusted $p$ is below 0.05; the two pairs in bold
  are separated by the Nemenyi test only, all others by the Wilcoxon test
  only. The last column gives the clustered pairwise Diebold--Mariano $p$ for
  the same pair.}
\label{tab:posthoc-disagreements}
\begin{tabular}{rllrrr}
\toprule
 & & & Mean-rank & Wilcoxon $p$ & Pairwise \\
Horizon & Lower mean rank & Higher mean rank & difference & (Holm) & $p$ \\
\midrule
4  & AutoETS         & Prophet         & 0.488 & $<$0.001 & 0.004 \\
4  & AutoTheta       & LightGBM-local  & 0.578 & 0.033    & $<$0.001 \\
4  & AutoTheta       & TFT             & 0.267 & 0.001    & 0.036 \\
4  & AutoTheta       & Toto            & 0.750 & $<$0.001 & 0.010 \\
4  & TabPFN-TS       & DLinear         & 0.340 & 0.043    & 0.002 \\
4  & Toto            & LightGBM-global & 0.621 & 0.014    & 0.106 \\
4  & Seasonal naive  & PatchTST        & 0.555 & $<$0.001 & 0.012 \\
4  & TabPFN-TS       & TFT             & 0.615 & $<$0.001 & 0.002 \\
\midrule
13 & TimesFM-2.5     & AutoARIMA       & \textbf{0.967} & 0.357 & 0.518 \\
13 & Prophet         & LightGBM-local  & \textbf{0.801} & 0.555 & 0.828 \\
13 & Toto            & AutoETS         & 0.615 & $<$0.001 & 0.029 \\
13 & AutoTheta       & LightGBM-local  & 0.416 & 0.019    & 0.002 \\
13 & TabPFN-TS       & DLinear         & 0.549 & $<$0.001 & 0.002 \\
13 & Toto            & LightGBM-global & 0.724 & $<$0.001 & 0.080 \\
13 & TTM             & LightGBM-global & 0.614 & 0.002    & 0.120 \\
13 & LightGBM-local  & Toto            & 0.695 & 0.009    & 0.258 \\
13 & Naive           & PatchTST        & 0.024 & 0.009    & 0.963 \\
13 & Seasonal naive  & PatchTST        & 0.385 & $<$0.001 & 0.083 \\
\bottomrule
\end{tabular}
\end{table}

\section{Cluster configuration and raw timings}
\label{app:cluster}

Every measurement was taken on one Databricks single-node cluster, whose
definition is released with the code and reproduced here with the
account-specific fields removed. The node is an Azure
Standard\_NC8as\_T4\_v3 (8 vCPUs, 56~GB, one NVIDIA Tesla T4 with 16~GB)
running Databricks Runtime 17.3 LTS ML for GPU, Python 3.12.3 and torch
2.10.0 with CUDA 12.8. No worker nodes were attached and no other job ran
on the node during a run.

\begin{verbatim}
{
  "spark_version": "17.3.x-gpu-ml-scala2.13",
  "node_type_id": "Standard_NC8as_T4_v3",
  "driver_node_type_id": "Standard_NC8as_T4_v3",
  "num_workers": 0,
  "data_security_mode": "SINGLE_USER",
  "runtime_engine": "STANDARD",
  "autotermination_minutes": 120,
  "spark_conf": {
    "spark.master": "local[*, 4]",
    "spark.databricks.cluster.profile": "singleNode"
  },
  "azure_attributes": {
    "availability": "ON_DEMAND_AZURE",
    "first_on_demand": 1
  }
}
\end{verbatim}

Table~\ref{tab:packages} lists the package versions the run recorded.
Table~\ref{tab:fold-timings} gives the per-fold fit and prediction times
behind Table~\ref{tab:cost} at the four-week horizon, each the median over
the three repeats. For thirteen of the seventeen models the fit serves both
horizons; the four neural global models refit per horizon, and their
thirteen-week fits are longer (N-HiTS 21.4 seconds against 16.4, TFT 53.2
against 44.7), which is why Table~\ref{tab:cost} carries a fit column per
horizon. The five folds agree to within about ten percent for every model except
in the first fold of Chronos-2 and Toto, which is up to 0.8 seconds slower. AutoARIMA varies most in absolute
terms, from 3{,}252 to 3{,}584 seconds, because its per-series order search
depends on the training window.

\begingroup\footnotesize
\begin{table}[htbp]
\centering
\caption{Package versions recorded by the run.}
\label{tab:packages}
\begin{tabular}{ll}
\toprule
package & version \\
\midrule
python & 3.12.3 \\
pandas & 2.3.3 \\
numpy & 2.5.2 \\
scipy & 1.18.1 \\
statsforecast & 2.1.1 \\
mlforecast & 1.1.0 \\
neuralforecast & 3.2.1 \\
lightgbm & 4.7.0 \\
prophet & 1.4.0 \\
torch & 2.10.0 \\
optuna & 4.9.0 \\
mlflow & 3.0.1 \\
chronos & 2.3.1 \\
timesfm & 2.0.2 \\
toto & 0.2.0 \\
tabpfn\_time\_series & 1.2.0 \\
tsfm\_public & 0.3.8 \\
transformers & 5.15.1 \\
torch (build) & 2.10.0+cu128 \\
\bottomrule
\end{tabular}
\end{table}

\endgroup

\begin{widetables}
\begin{table}[htbp]
\centering
\caption{Fit and prediction seconds per fold at the four-week horizon
  over the 1{,}000 series of the main comparison, each the median over
  three repeats. Folds are numbered by forecast origin, earliest first.}
\label{tab:fold-timings}
\begin{tabular}{@{}lrrrrrrrrrr@{}}
\toprule
 & \multicolumn{5}{c}{fit, fold} & \multicolumn{5}{c}{prediction, fold} \\
\cmidrule(lr){2-6}\cmidrule(l){7-11}
model & 1 & 2 & 3 & 4 & 5 & 1 & 2 & 3 & 4 & 5 \\
\midrule
\multicolumn{11}{@{}l}{\emph{Baselines}} \\
Naive & 4.59 & 4.58 & 4.61 & 4.61 & 4.59 & 0.96 & 0.98 & 0.94 & 1.02 & 0.99 \\
Seasonal naive & 4.58 & 4.60 & 4.60 & 4.60 & 4.65 & 0.98 & 0.99 & 0.97 & 0.99 & 0.97 \\
\midrule
\multicolumn{11}{@{}l}{\emph{Local}} \\
AutoARIMA & 3{,}451.8 & 3{,}260.7 & 3{,}252.0 & 3{,}583.7 & 3{,}491.8 & 2.06 & 2.21 & 2.16 & 2.15 & 2.16 \\
AutoETS & 40.2 & 40.6 & 41.9 & 42.2 & 42.4 & 1.31 & 1.33 & 1.34 & 1.33 & 1.32 \\
AutoTheta & 10.9 & 11.4 & 11.8 & 11.8 & 12.0 & 1.25 & 1.26 & 1.23 & 1.21 & 1.28 \\
Prophet & 75.0 & 75.2 & 75.9 & 76.3 & 76.6 & 41.6 & 41.2 & 42.2 & 41.0 & 42.4 \\
LightGBM-local & 266.8 & 271.3 & 279.4 & 283.2 & 281.2 & 37.7 & 37.6 & 38.3 & 37.7 & 38.4 \\
\midrule
\multicolumn{11}{@{}l}{\emph{Global}} \\
LightGBM-global & 5.69 & 5.78 & 5.37 & 5.81 & 5.74 & 0.07 & 0.08 & 0.09 & 0.08 & 0.07 \\
TFT & 44.6 & 44.5 & 44.8 & 45.0 & 44.7 & 0.46 & 0.46 & 0.47 & 0.45 & 0.46 \\
PatchTST & 53.7 & 53.9 & 54.1 & 53.7 & 53.8 & 0.63 & 0.63 & 0.62 & 0.62 & 0.63 \\
N-HiTS & 16.5 & 16.4 & 16.4 & 16.4 & 16.3 & 0.47 & 0.49 & 0.46 & 0.46 & 0.46 \\
DLinear & 7.26 & 7.32 & 7.34 & 7.29 & 7.27 & 0.25 & 0.24 & 0.24 & 0.24 & 0.25 \\
\midrule
\multicolumn{11}{@{}l}{\emph{Foundation (zero-shot)}} \\
Chronos-2 & 1.65 & 1.35 & 1.39 & 1.35 & 1.38 & 0.90 & 0.89 & 0.89 & 0.90 & 0.91 \\
TimesFM-2.5 & 2.47 & 2.45 & 2.43 & 2.41 & 2.41 & 3.38 & 3.39 & 3.34 & 3.31 & 3.39 \\
Toto & 3.73 & 2.95 & 2.92 & 2.90 & 2.91 & 59.6 & 60.5 & 60.5 & 60.6 & 60.6 \\
TabPFN-TS & 3.30 & 3.43 & 3.32 & 3.32 & 3.36 & 1{,}595.5 & 1{,}605.4 & 1{,}624.4 & 1{,}605.3 & 1{,}635.4 \\
TTM & 2.13 & 2.14 & 2.12 & 2.09 & 2.15 & 0.29 & 0.29 & 0.29 & 0.29 & 0.29 \\
\bottomrule
\end{tabular}
\end{table}

\end{widetables}

\section{Additional scaling material}
\label{app:scaling}

\begin{figure}[htbp]
  \centering
  \includegraphics[width=\linewidth]{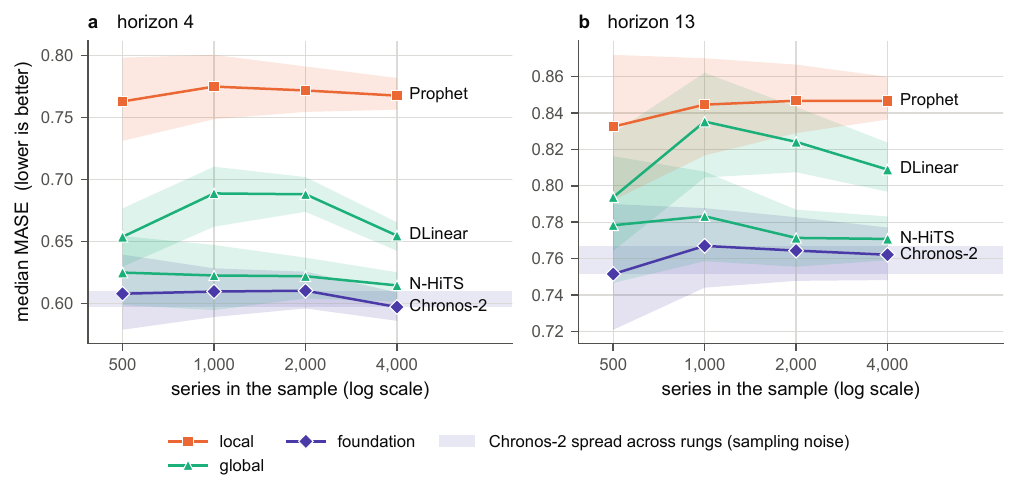}
  \caption{Median MASE over each rung's full sample against the number of
    series, at the four-week (a) and thirteen-week (b) horizons, log axis.
    The horizontal band is the zero-shot model's spread across rungs, which
    is the composition effect: it fits nothing, so its movement is the
    sample's.}
  \label{fig:scaling-full}
\end{figure}

Section~\ref{sec:scaling} reads the ladder on the 500 series every rung
shares. Figure~\ref{fig:scaling-full} and Table~\ref{tab:scaling-full}
give the view over each rung's full sample, which is the reading a
benchmark without a fixed evaluation set would have reported. The rungs
are nested but not identical, so composition moves every model: Chronos-2,
which fits nothing, moves by 2.2\% at four weeks and 2.1\% at thirteen
across the four rungs, and that spread is the composition effect alone.
Table~\ref{tab:paired-tests} gives the paired Wilcoxon signed-rank tests
behind the accuracy paragraph of Section~\ref{sec:scaling}: each model at
4{,}000 series against itself at 500, and each rung against AutoARIMA on
the same series.

\begin{widetables}
\begin{table}[htbp]
\centering
\caption{Median accuracy over each rung's full sample, and compute in
  seconds, against the number of series each model was run over. Rungs are
  nested but not identical, so composition moves every model; the
  zero-shot model's spread across rungs is that effect alone. Fit is the
  four-week fit time; cost is one fit plus one prediction per 1{,}000
  series.}
\label{tab:scaling-full}
\begin{tabular}{@{}lrrrrrrrr@{}}
\toprule
 & & \multicolumn{2}{c}{median MASE} & \multicolumn{2}{c}{median RMSSE} & & \multicolumn{2}{c}{cost per 1{,}000} \\
\cmidrule(lr){3-4}\cmidrule(lr){5-6}\cmidrule(l){8-9}
model & series & $h=4$ & $h=13$ & $h=4$ & $h=13$ & fit & $h=4$ & $h=13$ \\
\midrule
N-HiTS & 500 & 0.625 & 0.778 & 0.560 & 0.732 & 16.2 & 33.1 & 43.2 \\
 & 1{,}000 & 0.623 & 0.783 & 0.553 & 0.740 & 16.6 & 17.1 & 22.1 \\
 & 2{,}000 & 0.622 & 0.771 & 0.555 & 0.731 & 17.4 & 9.1 & 11.6 \\
 & 4{,}000 & 0.615 & 0.771 & 0.548 & 0.728 & 18.7 & 5.0 & 6.3 \\
\midrule
DLinear & 500 & 0.654 & 0.794 & 0.577 & 0.754 & 7.5 & 15.4 & 15.4 \\
 & 1{,}000 & 0.689 & 0.835 & 0.613 & 0.784 & 7.6 & 7.9 & 7.9 \\
 & 2{,}000 & 0.688 & 0.824 & 0.607 & 0.778 & 7.9 & 4.1 & 4.1 \\
 & 4{,}000 & 0.655 & 0.809 & 0.579 & 0.760 & 8.4 & 2.2 & 2.2 \\
\midrule
Prophet & 500 & 0.763 & 0.833 & 0.654 & 0.762 & 36.3 & 114.6 & 115.3 \\
 & 1{,}000 & 0.775 & 0.845 & 0.663 & 0.771 & 72.6 & 115.5 & 116.3 \\
 & 2{,}000 & 0.772 & 0.847 & 0.661 & 0.773 & 145.5 & 116.2 & 116.8 \\
 & 4{,}000 & 0.768 & 0.847 & 0.656 & 0.772 & 291.6 & 116.8 & 117.5 \\
\midrule
Chronos-2 & 500 & 0.608 & 0.752 & 0.550 & 0.727 & 1.3 & 3.6 & 3.4 \\
 & 1{,}000 & 0.610 & 0.767 & 0.552 & 0.735 & 1.4 & 2.3 & 2.2 \\
 & 2{,}000 & 0.610 & 0.764 & 0.548 & 0.731 & 1.6 & 1.6 & 1.6 \\
 & 4{,}000 & 0.597 & 0.762 & 0.537 & 0.726 & 1.9 & 1.3 & 1.4 \\
\bottomrule
\end{tabular}
\end{table}

\end{widetables}

\begingroup\footnotesize

\begin{table}[htbp]
\centering
\caption{Paired Wilcoxon signed-rank tests on per-series MASE, averaged over
  folds and repeats, on the 500 series every rung shares. The first three
  columns compare each model at 4{,}000 series with itself at 500: the median
  per-series change (negative is an improvement), the share of series that
  improved, and $p$. The last four give $p$ against AutoARIMA from the main
  run at each size. Chronos-2's forecasts differ between sizes only by
  floating-point noise, so its four $p$-values against AutoARIMA are equal.}
\label{tab:paired-tests}
\begin{tabular}{@{}lrrrrrrrr@{}}
\toprule
 & & \multicolumn{3}{c}{4{,}000 against 500} & \multicolumn{4}{c}{$p$ against AutoARIMA} \\
\cmidrule(lr){3-5}\cmidrule(l){6-9}
model & $h$ & change & improved & $p$ & 500 & 1{,}000 & 2{,}000 & 4{,}000 \\
\midrule
N-HiTS    & 4  & $-0.006$ & 56\% & 0.003 & 0.15 & 0.27 & 0.94 & 0.46 \\
          & 13 & $-0.002$ & 51\% & 0.86  & 0.28 & 0.33 & 0.82 & 0.19 \\
DLinear   & 4  & 0.003  & 47\% & 0.036 & $<$0.001 & $<$0.001 & $<$0.001 & $<$0.001 \\
          & 13 & 0.012  & 36\% & $<$0.001 & $<$0.001 & $<$0.001 & $<$0.001 & $<$0.001 \\
Prophet   & 4  & 0.001  & 46\% & 0.71  & $<$0.001 & $<$0.001 & $<$0.001 & $<$0.001 \\
          & 13 & 0.000  & 52\% & 0.24  & $<$0.001 & $<$0.001 & $<$0.001 & $<$0.001 \\
Chronos-2 & 4  & 0.000  & 2\%  & 0.65  & 0.74 & 0.74 & 0.74 & 0.74 \\
          & 13 & 0.000  & 2\%  & 0.16  & 0.38 & 0.38 & 0.38 & 0.38 \\
\bottomrule
\end{tabular}
\end{table}

\endgroup

\end{appendices}

\bibliography{references}

\end{document}